\pdfoutput=1

\documentclass{article} %
\usepackage{iclr2027_conference,times}

\usepackage{amsmath,amsfonts,bm}

\def\eqref#1{equation~\ref{#1}}

\def\1{\bm{1}}

\DeclareMathAlphabet{\mathsfit}{\encodingdefault}{\sfdefault}{m}{sl}
\SetMathAlphabet{\mathsfit}{bold}{\encodingdefault}{\sfdefault}{bx}{n}

\usepackage{amsmath}
\usepackage{amssymb}
\usepackage{amsthm}
\usepackage{mathtools}
\usepackage{bm}

\usepackage{booktabs}   %
\usepackage{graphicx}   %
\usepackage{amssymb}    %

\usepackage{booktabs}
\usepackage{multirow}
\usepackage{array}

\usepackage{xspace}
\usepackage{xcolor}
\usepackage{enumitem}
\usepackage{microtype}
\usepackage{natbib}

\usepackage[utf8]{inputenc} %
\usepackage[T1]{fontenc}    %
\usepackage{hyperref}       %
\usepackage{url}            %
\usepackage{booktabs}       %
\usepackage{amsfonts}       %
\usepackage{nicefrac}       %
\usepackage{microtype}      %
\usepackage{xcolor}         %
\usepackage{hyperref}
\usepackage{url}
\usepackage{alltt}                       %
\usepackage[skins,breakable]{tcolorbox}  %
\newcommand{\inq}{\textbf{Intent2Query}}

\title{\inq{}: From Natural Language Intent to Executable Spatiotemporal Queries for Multi-Agent Trajectory Retrieval}

\author{
Xia Wang \quad Ziyan An \quad Meiyi Ma \quad Jonathan Sprinkle\\
Vanderbilt University, Nashville, TN, USA\\
{\tt\small \{xia.wang, ziyan.an, meiyi.ma, jonathan.sprinkle\}@vanderbilt.edu}
}

\iclrfinalcopy %
\begin{document}

\maketitle

\begin{abstract}
Retrieving semantically meaningful spatiotemporal trajectories from large-scale driving data is essential for analyzing complex traffic behaviors and improving autonomous systems, yet multi-agent interactions evolving over continuous space and time make retrieval inherently difficult. Meanwhile, existing systems lack both formally verifiable query constraints and an accessible interface aligned with natural language intent, which is more intuitive and flexible than example-driven similarity mining. Such intent is often ambiguous and requires semantic grounding with quantitative, verifiable evidence.
We introduce \inq{}, a framework that translates natural-language intent into a formally defined spatiotemporal query language and executes retrieval programs under Boolean and quantitative semantics.
The proposed domain-specific language (DSL) is grounded in signal temporal logic (STL), enabling precise specification of multi-agent behaviors and spatiotemporal reasoning with quantitative robustness. 
Schema- and grammar-constrained parsing with deterministic validation guarantees executable queries. 
We further construct a human-annotated scene-level benchmark over intersection LiDAR data to evaluate parsing, retrieval and ranking performance. 
Against twelve baselines, including LLM-based judges and program synthesis, \inq{} achieves the highest F1 on all three datasets and outperforms every baseline on medium and hard queries. On our benchmark, it improves F1 from 0.573 to 0.738 over the strongest baseline with non-overlapping confidence intervals, more than doubles the precision of an untyped temporal-logic parser (0.744 vs.\ 0.352), and gains most of F1 on medium and hard queries (0.708 vs.\ 0.525). It needs no labeled examples or fine-tuning and runs in 11.4\,s per query on one CPU thread, while a frontier LLM judge (Claude Opus 5.5) costs \$1.71 and 270\,s per query and reaches lower F1 on 30 expert-written queries (0.706 vs.\ 0.753). Code: \href{https://github.com/Summer72Wang/Intent2Query}{github.com/Summer72Wang/Intent2Query}.
\end{abstract}

\begin{figure*}[h]
    \centering
    \includegraphics[width=.9\linewidth]{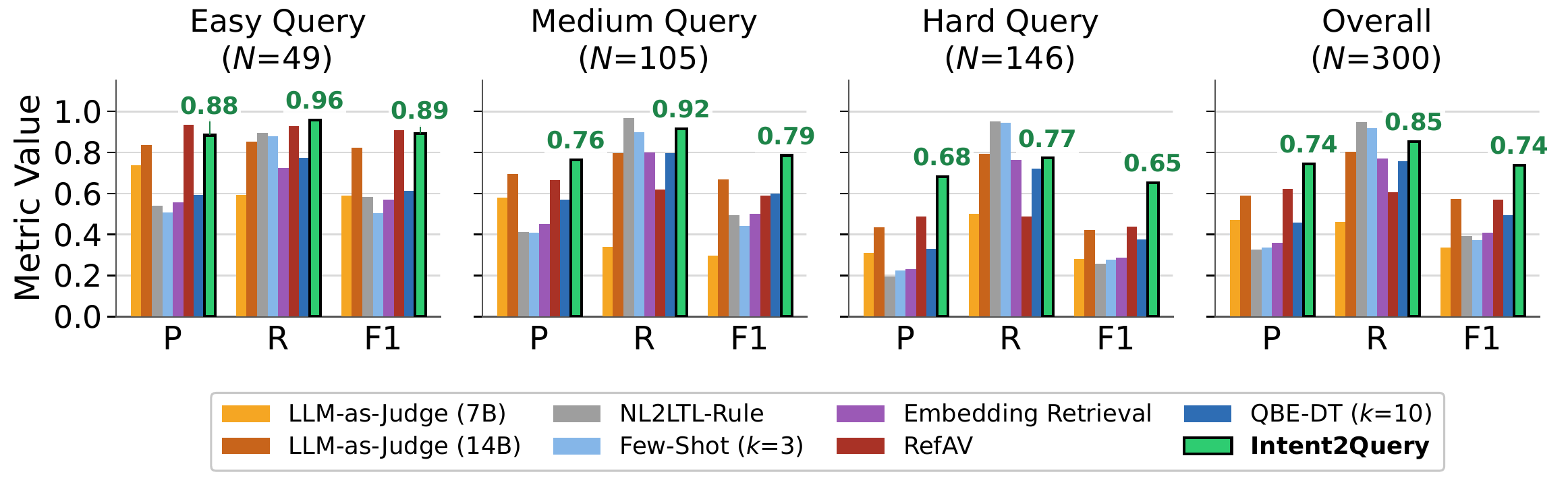}
    \label{fig:retreival_bars}
\end{figure*}

\section{Introduction}
\label{intro}

The rapid advancement of autonomous driving systems and advanced driver-assistance technologies has led to an unprecedented growth in high-fidelity spatiotemporal data. Large-scale trajectory datasets, collected through multi-modal sensor suites such as LiDAR, radar, and cameras, form the foundation of modern intelligent transportation research. Public datasets including highD~\cite{krajewski2018highd}, INTERACTION~\cite{zhan2019interaction}, Argoverse~\cite{chang2019argoverse,wilson2023argoverse}, nuScenes~\cite{caesar2020nuscenes}, and the Waymo Open Motion dataset~\cite{sun2020scalability} contain billions of kinematic states, capturing the complex and unscripted dynamics of multi-agent traffic interactions. These datasets provide critical empirical evidence for safety validation, rare-event discovery, and the development of interaction-aware learning systems. However, a fundamental bottleneck persists: the lack of effective mechanisms for semantically querying and retrieving specific spatiotemporal interaction scenarios. Identifying a precise multi-agent behavior, such as a vehicle braking sharply due to an encroaching pedestrian while another vehicle performs an unprotected left turn, requires reasoning over high-dimensional, continuous spatiotemporal signals with intricate temporal dependencies. In practice, researchers are often forced to rely on brittle, low-level scripts that approximate spatial conditions but fail to capture the compositional and temporal structure of such events.

Natural language offers the most intuitive and accessible interface for interacting with these datasets. The ability to describe a traffic scenario in plain language and retrieve corresponding real-world instances would significantly accelerate the development and validation of autonomous systems. However, direct text-based retrieval methods, which map natural language queries to trajectory data using embedding-based similarity search, lack formal guarantees of correctness and struggle with temporal compositionality, often conflating distinct event sequences that share similar spatial patterns.
Rule-based systems, while precise, require manually engineered query logic for each task, do not scale to the combinatorial diversity of query intents, and offer limited flexibility. 
This gap motivates the central research question: \emph{How can we translate unconstrained natural language into a formally grounded, executable spatiotemporal query, while guaranteeing retrieval correctness, efficiency, and interpretability over large-scale trajectory data?}

To address this challenge, we introduce \inq{}, a neural-symbolic framework that bridges natural language and formal query execution through a structured intermediate representation. The key idea is to decompose the problem into a natural language $\rightarrow$ formal query $\rightarrow$ retrieval pipeline. Natural language serves as an expressive interface for specifying intent, while a domain-specific language (DSL) provides a compositional, constrained, and formally grounded representation of spatiotemporal behaviors. This separation allows us to preserve the flexibility of natural language while enforcing correctness and executability through formal semantics.
Additionally, our DSL is grounded in signal temporal logic (STL), enabling precise specification of multi-agent interactions over continuous trajectories, along with quantitative robustness scores that measure the degree of satisfaction. To ensure reliability, we employ grammar-constrained semantic parsing that enforces syntactic and structural correctness during query generation, followed by deterministic validation to guarantee type safety and executability. This design ensures parsed queries correspond to a well-defined program, and retrieved results are accompanied by a verifiable, witness-backed explanation.

\paragraph{Contributions.}
\inq{} establishes a neural-symbolic paradigm for spatiotemporal trajectory retrieval that (1) provides an intuitive natural language interface, (2) ensures precision and compositional parsing of executable DSL query, and (3) enables verifiable, evidence-backed retrieval via robustness-aware semantics. By integrating language understanding with formal reasoning, our framework enables scalable and trustworthy querying of complex multi-agent traffic data.
\section{Related Work}
\label{related_work}

\paragraph{Trajectory retrieval and scenario search.}
Prior work on trajectory retrieval treats the problem as either query-by-example or representation-based ranking. \citeauthor{mell2023synthesizing} learns formal trajectory queries from labeled examples and demonstrates the value of quantitative semantics, but does not address natural-language intent. \citeauthor{zhanargoverse} introduces a benchmark for contextual multi-intent retrieval on Argoverse, framing the task as similarity search rather than intent-to-program translation. In autonomous driving, systems such as the natural language-based automatic identification system (AIS)~\cite{guo2025natural}, Driving-RAG~\cite{chang2026driving}, CARIM~\cite{ki2025carim}, and BEV-TSR~\cite{tang2025bev} improve accessibility via textualization, captioning, and shared text–scene embeddings. However, these methods remain similarity-driven: they do not produce executable queries, enforce compositional spatiotemporal constraints, or provide witness-backed evidence. Closest to our setting, RefAV~\cite{davidson2026refav} mines scenarios from Argoverse~2~\cite{wilson2023argoverse} by prompting an LLM to write Python programs over atomic functions that compose sets of (track, timestamp) pairs; its programs have no fixed formal semantics, metric temporal operators, or robustness-based ranking, and are not validated before execution. %

\paragraph{Scenario representation, indexing, and formal specification.}
A complementary line of work focuses on infrastructure for large-scale scenario management. MetaScenario~\cite{chang2022metascenario} provides a unified framework for scenario description, storage, annotation, and indexing, while \citeauthor{bakli2020distributed} demonstrates scalable spatiotemporal trajectory querying using distributed SQL. These systems enable efficient organization and retrieval but rely on structured schemas or hand-authored queries. Declarative languages further support formal reasoning: RoadLogic~\cite{bartocci2026declarative} compiles OpenSCENARIO~\cite{openscenario2} specifications into executable simulations with solver-backed guarantees.

\paragraph{Natural language to formal logic and ambiguity-aware semantic parsing.}
NL2LTL~\cite{fuggitti2023nl2ltl}, NL2TL~\cite{chen2023nl2tl}, and nl2spec~\cite{cosler2023nl2spec} show that LLMs can translate natural language into temporal logic over abstract atomic propositions, with interactive tools supporting refinement and repair. AMBROSIA~\cite{saparina2024ambrosia} highlights ambiguity as a core challenge for executable semantic parsing, even in structured database settings. These works motivate the use of a formal intermediate representation in \inq{}, but do not address multi-agent continuous trajectories, map-grounded traffic predicates, variable binding, or retrieval-oriented witness semantics. Relatedly, UltraQuery~\cite{galkin2024foundation} demonstrates compositional logical reasoning with strong zero-shot generalization, but operates on discrete knowledge graphs rather than continuous spatiotemporal data.

\paragraph{Constrained decoding and neural-symbolic reasoning.}
\inq{} builds on advances in reliable structured generation and neural-symbolic inference. \citeauthor{geng2023grammar} shows that context-free grammars enable flexible, unified constraints for LLM outputs, including input-dependent grammars without finetuning. \citeauthor{baranowski2021grammar} integrates LR parsers~\cite{knuth1965translation} into neural decoders to enforce syntactic validity with minimal overhead, while \citeauthor{park2025flexible} improves scalability by reducing preprocessing cost while preserving soundness. These works demonstrate that explicit grammatical constraints enhance validity and reliability. SEM-CTRL~\cite{albinhassan2025sem} further enforces semantic constraints, and Logic-LM~\cite{pan2023logic} and Logic-LM++~\cite{kirtania2024logic} combine LLMs with symbolic solvers for faithful structured reasoning.

\section{Problem Formulation}
\label{sec:problem}

\paragraph{Problem.}
We study the problem of retrieving spatiotemporal multi-agent traffic scenes from large-scale trajectory datasets $\mathcal{D}$ using NL intent $\ell$ and DSL query $q$. 

\paragraph{Scene model.}
Let $\mathcal{D}=\{\sigma_1,\dots,\sigma_N\}$ denote a corpus of scenes, where each scene is a finite multi-agent trajectory trace.
A scene is defined as \(\sigma = (\mathcal{A}, \mathcal{Z}, \tau, \mathbf{y})\), where $\mathcal{A} = \{a_1, a_2, \dots, a_M\}$ is a finite set of agents, $\mathcal{Z}$ is a set of map zones, $\tau=(t_0,\dots,t_T)$ is a discrete time grid, and $\mathbf{y}(a,t)$ gives the continuous state (e.g., position, velocity) of agent $a\in A$ at time $t\in\tau$. Each agent has a semantic type $type(a)\in\mathcal{T}$, where $\mathcal{T}=\{\texttt{Vehicle},\texttt{Pedestrian},\texttt{Cyclist}, \dots \}$.

\paragraph{Natural language to executable queries.}
Given a NL intent $\ell$, a semantic parser $p$ maps it to an executable query $q = p(\ell) \in \mathcal{L}$, where $\mathcal{L}$ is a well-defined spatiotemporal multi-agent query DSL. A query has the form \(q=\exists \mathcal{X}[\mathcal{D}].\phi\),
where $\mathcal{X} = \{x_1, \dots, x_n\}$ is a set of typed agent variables in scene base $\mathcal{D}$, and $\phi$ is a temporal logic formula over these variables. A variable assignment $\nu : \mathcal{X} \rightarrow \mathcal{A}$ maps each variable $x \in \mathcal{X}$ to a concrete agent $\nu(x) \in \mathcal{A}$ in the scene, subject to type constraints. The formula $\phi$ is constructed from atomic predicates over continuous signals, geometric relations, map-aware predicates, and event macros, composed using Boolean and temporal operators.

\paragraph{Retrieval execution.}
For a scene $\sigma$ and a variable assignment $\nu: \mathcal{X} \rightarrow \mathcal{A}$, the satisfaction relation $(\sigma,\nu,t)\models \phi$ determines whether $\phi$ holds at time $t$. To enable graded retrieval, we define a quantitative robustness function $\rho(\sigma,\nu,\phi,t)\in\mathbb{R}$ that measures the degree of satisfaction. The scene-level score is computed as \(Score(\sigma,q) = \max_{\nu} \max_{t\in\tau} \rho(\sigma,\nu,\phi,t)\), and a scene is considered a match if $Score(\sigma,q)>0$. The retrieval objective is therefore \(\mathcal{O}_{r}(x) = \{\sigma \in \mathcal{D} \mid Score(\sigma, q) > 0\}\).

\begin{figure*}[h]
    \centering
    \includegraphics[width=\linewidth]{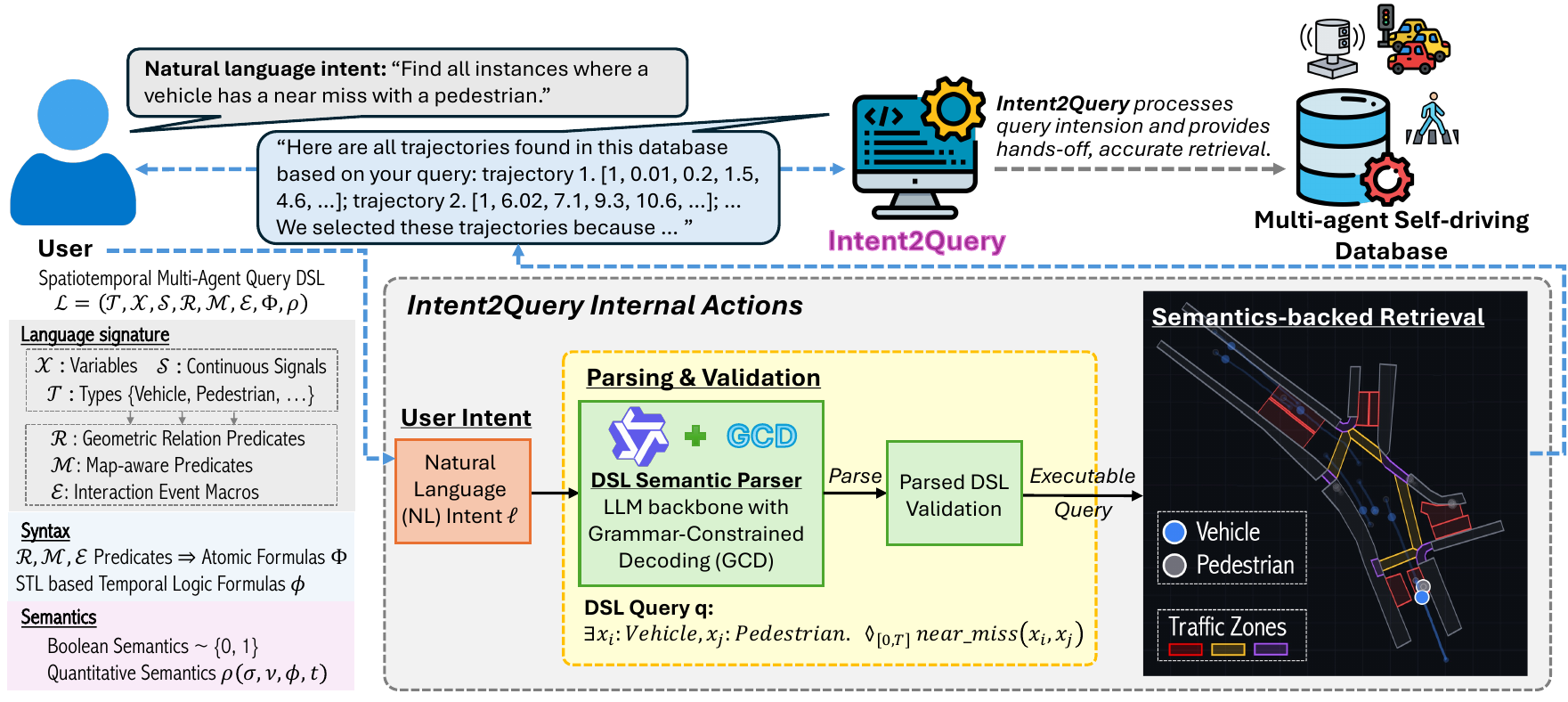}
    \caption{User interaction and components of Intent2Query.}
    \label{fig:framework-all}
\end{figure*}

\vspace{-8pt}

\section{Method}
\label{method}

Figure~\ref{fig:framework-all} shows user interaction and components of \inq{}.

\subsection{Spatiotemporal Multi-Agent Query DSL}
\label{sec:dsl}

We formalize a typed, map-aware spatiotemporal query language $\mathcal{L}$ for retrieving traffic scenes from empirical multi-agent trajectory corpora $\mathcal{D}$. 
Formally, the DSL is defined as
\[
\mathcal{L} = (\mathcal{T}, \mathcal{X}, \mathcal{S}, \mathcal{R}, \mathcal{M}, \mathcal{E}, \Phi, \rho),
\]
where $\mathcal{T}$ is the set of types, $\mathcal{X}$ is the set of typed variables, $\mathcal{S}$ is the signal algebra, $\mathcal{R}$ is the set of geometric relation predicates, $\mathcal{M}$ is the set of map-aware predicates, $\mathcal{E}$ is the set of interaction event macros, $\Phi$ is the temporal formula language, and $\rho$ is the quantitative semantics.

\paragraph{Language signature.}
A variable is written as $x:\tau_x$ with $\tau_x \in \mathcal{T}$, and $\mathcal{X}=\{x_1,\dots,x_n\}$ denotes the declared variables. 

Continuous signals $\mathcal{S}$ over agents and time contains unary signals and pairwise signals.
For instance, unary signals contain position $pos(x,t)\in\mathbb{R}^2$, velocity $vel(x,t)\in\mathbb{R}^2$, 
heading $heading(x,t)\in\mathbb{R}$, speed $speed(x,t)\in\mathbb{R}$, 
acceleration $accel(x,t)\in\mathbb{R}$, and yaw rate $yaw\_rate(x,t)\in\mathbb{R}$. 
Pairwise signals include distance $distance(x_i,x_j,t)\in\mathbb{R}$, 
relative velocity $rel\_vel(x_i,x_j,t)\in\mathbb{R}^2$, 
closing speed $closing\_speed(x_i,x_j,t)\in\mathbb{R}$, 
and time-to-collision $ttc(x_i,x_j,t)\in\mathbb{R}\cup\{+\infty\}$. 
All signals are derived from trajectory data.

Predicates over agents and time include $\mathcal{R}$, $\mathcal{M}$, and $\mathcal{E}$. These predicates enable compact, compositional, and interpretable representations of complex multi-agent behaviors.
\begin{itemize}
    \item Geometric relation predicates $\mathcal{R}$ include proximity, approach, and collision risk relations such as $near(x_i,x_j,t)$, $approaching(x_i,x_j,t)$, and $conflict\_proximity(x_i,x_j,t)$, defined via thresholded continuous signals (e.g., distance, closing speed, and time-to-collision).
    \item Map-aware predicates $\mathcal{M}$ capture both region membership and directional spatial relations. We define predicates $inside$, $ahead\_of$, and $behind$, where $inside$ encodes zone membership based on polygonal geometry, and the directional predicates are defined from relative positions under a heading-aligned local coordinate frame, capturing longitudinal relationships between agents and map regions. For example, $inside(x,z,t):=[pos(x,t)\in geom(z)]$ indicates that agent $x$ is inside zone $z$. These predicates enable reasoning over both semantic map regions and directional interactions in structured traffic environments.
    \item Interaction event macros $\mathcal{E}$ are derived operators that lift low-level predicates into higher-level temporal abstractions, including unary motion events such as $moving(x)$, $stop(x)$, $decelerating(x)$, and $hard\_brake(x)$, temporal behaviors such as $turn\_left(x)$ and $turn\_right(x)$ defined over yaw rate, and pairwise interaction events such as $near\_miss(x_i,x_j)$ based on joint distance and safety constraints. 
\end{itemize}

More complex behaviors combine map context and temporal composition, more examplesIntent2Query are in Appendix~\ref{app:signals_predicates}.

\paragraph{Syntax.}
Let $\sim \in \{<,\le,>,\ge,=\}$. Atomic formulas are
\[
\pi ::= f(\bar{x},t)\sim c \mid r(\bar{x},t)\mid m(\bar{x},t)\mid e(\bar{x}),
\]
where atomic formulas $\pi \in \Phi$ are constructed from the components of the DSL signature, consisting of (i) signal comparisons $s(\bar{x},t)\sim c$ with $s \in \mathcal{S}$ and $c$ as a threshold, (ii) geometric relation predicates $r(\bar{x},t)$ with $r \in \mathcal{R}$, (iii) map-aware predicates $m(\bar{x},t)$ with $m \in \mathcal{M}$, and (iv) interaction event macros $e(\bar{x})$ with $e \in \mathcal{E}$. $\bar{x}$ indicates one or more typed variables, and $t$ is the time.

Temporal logic formulas are generated by
\[
\phi ::= \pi
\mid \neg \phi
\mid \phi_1\wedge \phi_2
\mid \phi_1\vee \phi_2
\mid \Diamond_{[a,b]}\phi
\mid \Box_{[a,b]}\phi
\mid \phi_1\mathcal{U}_{[a,b]}\phi_2,
\]
where $0 \le a \le b < \infty$. A query is defined as
\[
q ::= \exists x_1:\tau_1,\dots,x_n:\tau_n\ [D].\ \phi,
\]
which specifies a set of typed agent variables together with a temporal formula. 
For example, the natural-language query “a vehicle brakes hard” can be expressed as
\[
\exists x:\texttt{Vehicle}.\ \Diamond_{[0,T]} hard\_brake(x),
\]
where the existential quantifier declares the agent variable and the formula $\phi$ encodes the temporal condition. 
Additional NL–to–DSL query mapping benchmark are provided in Appendix~\ref{app:benchmark_mappings}.

\paragraph{Boolean Semantics.} Given a scene $\sigma$, assignment $\nu$, and time $t$, the satisfaction relation $(\sigma,\nu,t)\models \phi$ is defined inductively.

For signal comparisons, let $\sim \in \{<,\le,>,\ge,=\}$: 
\[
(\sigma,\nu,t)\models f(\bar{x},t)\sim c
\iff f(\nu(\bar{x}),t)\sim c.
\]

For geometric relation and map-aware predicates:
\[
(\sigma,\nu,t)\models r(\bar{x},t) \iff r(\nu(\bar{x}),t)=1,
\quad
(\sigma,\nu,t)\models m(\bar{x},t) \iff m(\nu(\bar{x}),t)=1.
\]

Event macros are evaluated via expansion:
\[
(\sigma,\nu,t)\models e(\bar{x}) \iff (\sigma,\nu,t)\models expand(e(\bar{x})).
\]

For bounded temporal operators:
\[
(\sigma,\nu,t)\models \Diamond_{[a,b]}\phi
\iff \exists t' \in [t+a,t+b] : (\sigma,\nu,t')\models \phi,
\]
\[
(\sigma,\nu,t)\models \Box_{[a,b]}\phi
\iff \forall t' \in [t+a,t+b] : (\sigma,\nu,t')\models \phi,
\]
\[
(\sigma,\nu,t)\models \phi_1\mathcal{U}_{[a,b]}\phi_2
\iff
\exists t' \in [t+a,t+b]
\text{ s.t. } (\sigma,\nu,t')\models\phi_2
\]
\[
\forall t''\in[t,t']:\ (\sigma,\nu,t'')\models\phi_1.
\]

\paragraph{Quantitative Semantics.}

To enable graded evaluation, each formula is associated with a robustness score \(\rho(\sigma,\nu,\phi,t)\in\mathbb{R}\cup\{\pm\infty\}\).

For signal comparisons,
\[
\rho(\sigma,\nu,f(\bar{x},t)\ge c,t)=f(\nu(\bar{x}),t)-c,
\quad
\rho(\sigma,\nu,f(\bar{x},t)\le c,t)=c-f(\nu(\bar{x}),t).
\]

For Boolean predicates $\pi \in \mathcal{R}\cup\mathcal{M}$,
\[
\rho(\sigma,\nu,\pi,t)=
\begin{cases}
+\kappa & \text{if } (\sigma,\nu,t)\models \pi,\\
-\kappa & \text{otherwise,}
\end{cases}
\]
with a fixed constant $\kappa>0$.

Robustness for composite formulas follows standard STL semantics:
\[
\rho(\sigma,\nu,\neg\phi,t)=-\rho(\sigma,\nu,\phi,t),
\]
\[
\rho(\sigma,\nu,\phi_1\wedge\phi_2,t)=
\min\big(\rho(\sigma,\nu,\phi_1,t),\rho(\sigma,\nu,\phi_2,t)\big),
\]
\[
\rho(\sigma,\nu,\phi_1\vee\phi_2,t)=
\max\big(\rho(\sigma,\nu,\phi_1,t),\rho(\sigma,\nu,\phi_2,t)\big).
\]

For temporal operators,
\[
\rho(\sigma,\nu,\Diamond_{[a,b]}\phi,t)=
\max_{t'\in[t+a,t+b]}\rho(\sigma,\nu,\phi,t'),
\]
\[
\rho(\sigma,\nu,\Box_{[a,b]}\phi,t)=
\min_{t'\in[t+a,t+b]}\rho(\sigma,\nu,\phi,t'),
\]
\[
\rho(\sigma,\nu,\phi_1\mathcal{U}_{[a,b]}\phi_2,t)
=
\max_{t'\in[t+a,t+b]}
\min\left(
\rho(\sigma,\nu,\phi_2,t'),
\min_{t''\in[t,t']}\rho(\sigma,\nu,\phi_1,t'')
\right).
\]

\subsection{Retrieval Execution}
\label{sec:retrieval_execution}

Given a parsed query $q=\exists \mathcal{X}[\mathcal{D}] . \phi$, \inq{} retrieves matching scenes by evaluating the temporal formula $\phi$ over a database of multi-agent trajectories using the aforementioned semantics.
The execution pipeline consists of three stages: (i) macro expansion, (ii) variable binding, and (iii) robustness evaluation. First, high-level event macros are expanded into equivalent formulas over primitive signals and predicates. Second, for each scene $\sigma$, the system enumerates all valid assignments $\nu$ that bind query variables $\mathcal{X}$ to agent trajectories consistent with type constraints. Third, for each $(\sigma,\nu)$ pair, the formula $\phi$ is evaluated over time to compute a quantitative robustness trace.
We adopt standard discrete-time STL robustness semantics~\cite{donze2010breach,deshmukh2017robust}. Each atomic predicate is evaluated as a real-valued signal over time, and composite formulas are evaluated recursively using max--min operations corresponding to temporal operators. For a given assignment $\nu$, this yields a robustness signal $\rho(\sigma,\nu,\phi,t)$ over the time horizon.
Finally, scenes with $Score(\sigma,q) > 0$ are returned and ranked by their scores, enabling graded retrieval based on the degree of satisfaction.

\subsection{Grammar-Constrained Neural Semantic Parsing}
\label{sec:gcsp}

Our DSL is a structured, typed query language with a fixed predicate inventory and temporal operators, naturally defined by a formal grammar. We adopt a neural-symbolic approach with grammar-constrained semantic parsing, mapping natural language intents directly to executable DSL queries while ensuring well-formed outputs. The LLM performs semantic interpretation, while the DSL schema constrains generation to syntactically and semantically valid programs, mitigating schema drift (e.g., invalid structures, missing bindings) and semantic drift (e.g., unsupported predicates, type inconsistencies).
Given input $\ell$ and DSL grammar $\mathcal{G}$, the parser generates $\hat{z} = f_\theta(\ell; \mathcal{G})$, which is transformed into a validated program $z^\star = \mathcal{V}(\mathcal{R}^D(\mathcal{N}(\hat{z})))$ via normalization $\mathcal{N}$, deterministic repair $\mathcal{R}^D$, and grammar-level validation $\mathcal{V}$. Only validated outputs are compiled for execution.
The parser is conditioned on a dynamically constructed DSL registry specifying predicates, types, and operators, ensuring consistency and reducing hallucination as the language evolves. Strict validation enforces binding consistency, predicate arity, type compatibility, and temporal constraints, with lightweight repairs applied only when unambiguous. This guarantees that all accepted programs are executable and semantically grounded.

\section{Experiments}
\label{sec:experiments}

We evaluate \inq{} along three axes: (i) \emph{parsing performance}, measuring whether NL
intents are translated into faithful and executable DSL programs; (ii) \emph{retrieval
performance}, measuring whether DSL queries retrieve the correct traffic scenes; and
(iii) \emph{cross-dataset generalization}, measuring whether the same parser, executor, and
DSL transfer to trajectory corpora the system was not designed around. Appendix~\ref{app:baselines} gives the implementation and configuration of every baseline, and Appendix~\ref{app:parsing} extends the parsing evaluation; a component ablation and a runtime and scalability analysis appear in Appendices~\ref{app:exp_ablation} and~\ref{app:runtime}. Unless noted otherwise, all experiments were conducted on a Mac with M1 Pro
chip and 32\,GB memory.

\subsection{Experimental Setup}
\label{sec:exp_setup}

\paragraph{Benchmark construction.}
We construct a benchmark of 300 unique NL traffic-scene search intents paired with DSL
annotations and scene-level relevance labels. 
Thirty intents are written directly by domain experts; the remaining are
generated under expert supervision using LLM generator, then expert-verified. 
Queries are enumerated
from DSL grammar coverage following a documented protocol, and were authored before
inspecting the scene corpus, so the benchmark is not screened for queries the corpus happens
to satisfy. 
The benchmark queries span three difficulty levels of easy, medium, and hard, and they are organized into six semantic categories of fifty queries each: unary motion, pairwise geometry, safety-oriented, temporal composition, map-aware zone queries, and interaction-event macros; detailed difficulty statistics across categories and datasets, together with representative examples for each difficulty level and semantic category, are provided in Appendix~\ref{app:benchmark_mappings}.

\paragraph{Scene corpora and cross-dataset evaluation.}
LADDMS~\cite{barbour2025persistent} labels were initialized by a reference labeler, verified by two experts with disagreements resolved by a third, and include four graded relevance levels (exact/partial/negative/unsure) for ranking evaluation (Appendix~\ref{app:annotation_tool}).
To evaluate generalization beyond LADDMS, we additionally test on the public NGSIM~\cite{coifman2017critical} and INTERACTION~\cite{zhan2019interaction} datasets.
Because these datasets lack some semantic information required by the full benchmark, evaluation is restricted to their applicable query subsets, as summarized in Table~\ref{tab:dataset_stats}. 
On NGSIM and INTERACTION, relevance labels are binary and come from the same executable reference labeler as LADDMS, which is separate from \inq{}: it parses no language and runs no DSL program. LADDMS supports both retrieval and ranking evaluation, whereas NGSIM and INTERACTION are used to assess cross-dataset retrieval generalization.

\begin{table}[h]
\centering
\tiny
\setlength{\tabcolsep}{4pt}
\caption{Statistics of the three evaluation corpora.}
\label{tab:dataset_stats}
\begin{tabular}{l ccc}
\toprule
\textbf{Statistic} & \textbf{LADDMS} & \textbf{NGSIM} & \textbf{INTERACTION} \\
\midrule
Domain & urban intersection & highway & urban intersection \\
Agent tracks (instances) & 16{,}918 & 5{,}985 & 492 \\
Total trajectory-hours & 101.2\,h & 10.7\,h & 1.0\,h \\
Agent types & veh/ped/cyc & vehicle only & veh/ped \\
Map zone annotations & Yes & No & No \\
Missing categories & --- & map-aware, interaction & map-aware, interaction \\
Applicable queries & 300 & 86 & 200 \\
Easy / Medium / Hard & 49 / 105 / 146 & 23 / 37 / 26 & 42 / 83 / 75 \\
\bottomrule
\end{tabular}
\end{table}

\subsection{Parsing Performance}
\label{sec:exp_parsing}

\paragraph{Evaluation metrics.}
We evaluate NL$\rightarrow$DSL parsing using complementary metrics that capture correctness at
different levels. \textit{DSL Validity (DSLV)} measures the fraction of outputs that satisfy the DSL
grammar and semantic constraints. \textit{Executable Rate (Exec)} measures whether the parsed program
can be successfully executed, reflecting end-to-end functional correctness.
\textit{Predicate--Argument F1 (PAF1)} evaluates compositional structure by matching predicted
predicates and arguments against the gold program. \textit{Semantic Frame Accuracy (FrAc)} measures
whether the predicted program captures the correct high-level intent. For efficiency, we report
Latency and Overhead, where Overhead denotes the relative latency increase of GCD over the
corresponding unconstrained LLM inference.

\paragraph{Comparisons.}
Rule-based parsing uses hand-crafted regex templates and lexicon matching for deterministic,
zero-latency translation of supported query patterns. Additionally, we use the Qwen2.5 series
models at varying scales (0.5B, 1.5B, and 7B) to compare unconstrained LLM parsing against
adding GCD, where the same LLM parser is guided by formal grammar
constraints during decoding.

\paragraph{Result discussion.}
Table~\ref{tab:combined_parsing} reports parsing performance across the full 300-query benchmark. GCD substantially improves DSL validity and semantic parsing for smaller models. At 1.5B, validity increases from $0.14$ to $0.88$ on Easy queries and from $0.08$ to $0.73$ on Hard queries, with corresponding gains in predicate--argument F1 and frame accuracy. At 0.5B, GCD recovers executable programs, although semantic accuracy remains limited. In contrast, unconstrained 7B achieves the strongest overall parsing quality, while GCD reduces both validity and semantic accuracy, particularly on Hard queries (PAF1: $0.54$ to $0.07$). These findings suggest that grammar-guided generation benefits smaller models but may introduce restrictive prompting and validation effects at larger scales. 
See Appendix~\ref{app:parsing} for more details.

\begin{table*}[h]
\centering
\tiny
\setlength{\tabcolsep}{3pt}
\caption{Parsing quality and efficiency across query difficulty levels.}
\begin{tabular}{ll cccc cc cccc cc cccc cc}
\toprule
& & \multicolumn{6}{c}{\textbf{Easy Query (N = 40)}}
& \multicolumn{6}{c}{\textbf{Medium Query (N = 105)}}
& \multicolumn{6}{c}{\textbf{Hard Query (N = 146)}} \\
\cmidrule(lr){3-8} \cmidrule(lr){9-14} \cmidrule(lr){15-20}
Parser & Model
& DSLV & Exec & PAF1 & FrAc & Lat. & Over.
& DSLV & Exec & PAF1 & FrAc & Lat. & Over.
& DSLV & Exec & PAF1 & FrAc & Lat. & Over. \\
& & & & & & (ms) & (\%) & & & & & (ms) & (\%) & & & & & (ms) & (\%) \\
\midrule
Rule & ---
& 0.63 & 0.63 & 0.52 & 0.37 & 0 & ---
& 0.78 & 0.78 & 0.60 & 0.47 & 0 & ---
& 0.80 & 0.80 & 0.45 & 0.39 & 0 & --- \\
\midrule
LLM & 0.5b
& 0.00 & 0.00 & 0.00 & 0.00 & 1040 & ---
& 0.00 & 0.00 & 0.00 & 0.00 & 782 & ---
& 0.00 & 0.00 & 0.00 & 0.00 & 852 & --- \\
+GCD & 0.5b
& 0.47 & 0.47 & 0.10 & 0.15 & 6751 & +549
& 0.31 & 0.31 & 0.10 & 0.09 & 7947 & +917
& 0.48 & 0.48 & 0.08 & 0.17 & 5913 & +594 \\
\midrule
LLM & 1.5b
& 0.14 & 0.14 & 0.10 & 0.07 & 1462 & ---
& 0.10 & 0.10 & 0.03 & 0.04 & 1298 & ---
& 0.08 & 0.08 & 0.03 & 0.03 & 1449 & --- \\
+GCD & 1.5b
& \textbf{0.88} & \textbf{0.88} & 0.34 & 0.39 & 4513 & +209
& 0.66 & 0.66 & 0.32 & 0.26 & 5727 & +341
& 0.73 & 0.73 & 0.16 & 0.26 & 6576 & +354 \\
\midrule
LLM & 7b
& \textbf{0.88} & \textbf{0.88} & \textbf{0.78} & \textbf{0.73} & 5532 & ---
& \textbf{0.85} & \textbf{0.85} & \textbf{0.69} & \textbf{0.70} & 6067 & ---
& \textbf{0.91} & \textbf{0.91} & \textbf{0.54} & \textbf{0.64} & 7327 & --- \\
+GCD & 7b
& 0.84 & 0.84 & 0.33 & 0.37 & 7330 & +33
& 0.59 & 0.59 & 0.23 & 0.25 & 13684 & +126
& 0.43 & 0.43 & 0.07 & 0.18 & 15742 & +115 \\
\bottomrule
\end{tabular}
\label{tab:combined_parsing}
\end{table*}

\subsection{Retrieval Performance}
\label{sec:exp_retrieval}

\paragraph{Evaluation metrics.}
We evaluate retrieval across difficulty levels using macro-averaged \textit{Precision},
\textit{Recall}, and \textit{F1}. To assess ranking quality, we report \textit{Precision@10}, \textit{Recall@10}, and \textit{nDCG@10}, and the ranking of \inq{} at greater depths. 

\definecolor{cilo}{RGB}{178,34,34}    %
\definecolor{cihi}{RGB}{0,115,62}     %
\begin{table*}[h]
\centering\tiny
\setlength{\tabcolsep}{2.5pt}
\renewcommand{\arraystretch}{1.2}
\caption{Retrieval Precision (P), Recall (R), and F1 by difficulty on LADDMS.}
\label{tab:retrieval_prf}
\begin{tabular}{l ccc ccc ccc ccc}
\toprule
& \multicolumn{3}{c}{\textbf{Easy} (49 queries)} & \multicolumn{3}{c}{\textbf{Medium} (105 queries)}
& \multicolumn{3}{c}{\textbf{Hard} (146 queries)} & \multicolumn{3}{c}{\textbf{Overall} (300 queries)} \\
\cmidrule(lr){2-4} \cmidrule(lr){5-7} \cmidrule(lr){8-10} \cmidrule(lr){11-13}
Method & P & R & F1 & P & R & F1 & P & R & F1 & P & R & F1 \\
\midrule
Few-Shot ($k{=}1$) & $0.531$ & $0.811$ & $0.500$ & $0.430$ & $0.836$ & $0.438$ & $0.242$ & $0.933$ & $0.280$ & $0.355$ & $0.879$ & $0.371_{\textcolor{cilo}{-0.034}}^{\textcolor{cihi}{+0.034}}$ \\
Few-Shot ($k{=}3$) & $0.507$ & $0.879$ & $0.503$ & $0.409$ & $0.899$ & $0.443$ & $0.225$ & $0.945$ & $0.276$ & $0.335$ & $0.918$ & $0.372_{\textcolor{cilo}{-0.036}}^{\textcolor{cihi}{+0.037}}$ \\
Few-Shot ($k{=}10$) & $0.527$ & $0.822$ & $0.482$ & $0.429$ & $0.815$ & $0.439$ & $0.232$ & $0.838$ & $0.271$ & $0.349$ & $0.827$ & $0.364_{\textcolor{cilo}{-0.038}}^{\textcolor{cihi}{+0.039}}$ \\
\midrule
LLM-as-Judge (7B) & $0.739$ & $0.594$ & $0.591$ & $0.579$ & $0.340$ & $0.296$ & $0.311$ & $0.502$ & $0.280$ & $0.473$ & $0.460$ & $0.335_{\textcolor{cilo}{-0.055}}^{\textcolor{cihi}{+0.056}}$ \\
LLM-as-Judge (14B) & $0.836$ & $0.853$ & $0.823$ & $0.696$ & $0.797$ & $0.670$ & $0.435$ & $0.792$ & $0.422$ & $0.591$ & $0.803$ & $0.573_{\textcolor{cilo}{-0.052}}^{\textcolor{cihi}{+0.052}}$ \\
LLM-as-Judge (Opus 5.5)$^{\dagger}$ & $0.925$ & $0.925$ & $0.924$ & $0.883$ & $0.831$ & $0.844$ & $0.690$ & $0.520$ & $0.508$ & $0.803$ & $0.708$ & $0.706_{\textcolor{cilo}{-0.105}}^{\textcolor{cihi}{+0.097}}$ \\
\midrule
Embedding Retrieval & $0.558$ & $0.724$ & $0.570$ & $0.451$ & $0.800$ & $0.502$ & $0.230$ & $0.763$ & $0.288$ & $0.361$ & $0.769$ & $0.409_{\textcolor{cilo}{-0.036}}^{\textcolor{cihi}{+0.037}}$ \\
Embed\,+\,Rerank & $0.491$ & $0.925$ & $0.504$ & $0.376$ & $0.902$ & $0.398$ & $0.177$ & $0.962$ & $0.223$ & $0.298$ & $0.935$ & $0.330_{\textcolor{cilo}{-0.037}}^{\textcolor{cihi}{+0.038}}$ \\
\midrule
QBE-DT ($k{=}10$) & $0.593$ & $0.775$ & $0.614$ & $0.570$ & $0.796$ & $0.599$ & $0.331$ & $0.721$ & $0.376$ & $0.457$ & $0.756$ & $0.493_{\textcolor{cilo}{-0.041}}^{\textcolor{cihi}{+0.041}}$ \\
QBE-SVM ($k{=}10$) & $0.487$ & $0.781$ & $0.515$ & $0.490$ & $0.810$ & $0.526$ & $0.265$ & $0.779$ & $0.311$ & $0.380$ & $0.790$ & $0.420_{\textcolor{cilo}{-0.041}}^{\textcolor{cihi}{+0.042}}$ \\
QBE-STL ($k{=}10$) & $0.533$ & $0.807$ & $0.561$ & $0.520$ & $0.809$ & $0.545$ & $0.301$ & $0.782$ & $0.351$ & $0.415$ & $0.796$ & $0.453_{\textcolor{cilo}{-0.042}}^{\textcolor{cihi}{+0.043}}$ \\
\midrule
NL2LTL-Rule & $0.539$ & $0.896$ & $0.582$ & $0.413$ & $0.967$ & $0.495$ & $0.196$ & $0.950$ & $0.258$ & $0.328$ & $0.947$ & $0.394_{\textcolor{cilo}{-0.038}}^{\textcolor{cihi}{+0.039}}$ \\
RefAV & $0.934$ & $0.929$ & $0.910$ & $0.666$ & $0.619$ & $0.589$ & $0.488$ & $0.488$ & $0.439$ & $0.623$ & $0.606$ & $0.569_{\textcolor{cilo}{-0.045}}^{\textcolor{cihi}{+0.044}}$ \\
\midrule
\textbf{\inq{}} & $\mathbf{0.884}$ & $\mathbf{0.958}$ & $\mathbf{0.892}$ & $\mathbf{0.764}$ & $\mathbf{0.915}$ & $\mathbf{0.785}$ & $\mathbf{0.682}$ & $\mathbf{0.773}$ & $\mathbf{0.652}$ & $\mathbf{0.744}$ & $\mathbf{0.853}$ & $\mathbf{0.738}_{\textcolor{cilo}{-0.032}}^{\textcolor{cihi}{+0.031}}$ \\
\quad\textit{w/ oracle DSL} & $\mathit{0.919}$ & $\mathit{0.993}$ & $\mathit{0.942}$ & $\mathit{0.861}$ & $\mathit{0.908}$ & $\mathit{0.847}$ & $\mathit{0.893}$ & $\mathit{0.725}$ & $\mathit{0.767}$ & $\mathit{0.886}$ & $\mathit{0.833}$ & $\mathit{0.823}_{\textcolor{cilo}{-0.027}}^{\textcolor{cihi}{+0.026}}$ \\
\bottomrule
\multicolumn{13}{l}{$^{\dagger}$Evaluated only on the subset Q01--Q30, the 30 expert-written queries (7 Easy, 9 Medium, 14 Hard).} \\
\end{tabular}
\end{table*}

\paragraph{Baselines.}
We compare \inq{} against twelve baselines spanning five families; Appendix~\ref{app:baselines} gives their implementations and configurations.
\textit{Feature-based}: Few-shot similarity retrieval over scene feature vectors with
$k \in \{1,3,10\}$ labeled examples.
\textit{LLM}: LLM-as-Judge, which prompts Qwen2.5-7B or Qwen2.5-14B to judge query--scene relevance
from textual scene captions.
\textit{Neural retrieval}: a bi-encoder (Embedding Retrieval) that scores structured scene
captions against the query, and a cross-encoder (Embed\,+\,Rerank) that rescores every scene.
\textit{Query-by-example}: given $k{=}10$ positive and negative scenes per query, QBE-DT
(decision tree), QBE-SVM, and QBE-STL (STL template mining) learn a per-query scene classifier.
\textit{Executable programs}: NL2LTL-Rule, a rule-based analogue of NL-to-temporal-logic
translators~\citep{fuggitti2023nl2ltl,chen2023nl2tl}, outputs Linear Temporal Logic (LTL) without typed
bindings, map predicates, or robustness; RefAV~\citep{davidson2026refav}, originally built for Argoverse~2~\citep{wilson2023argoverse},
prompts LLM to write a Python program composing sets from atomic trajectory functions,
without metric temporal operators or robustness. Both isolate what our DSL adds beyond program execution.

\begin{figure*}[h]
    \centering
    \includegraphics[width=.9\linewidth]{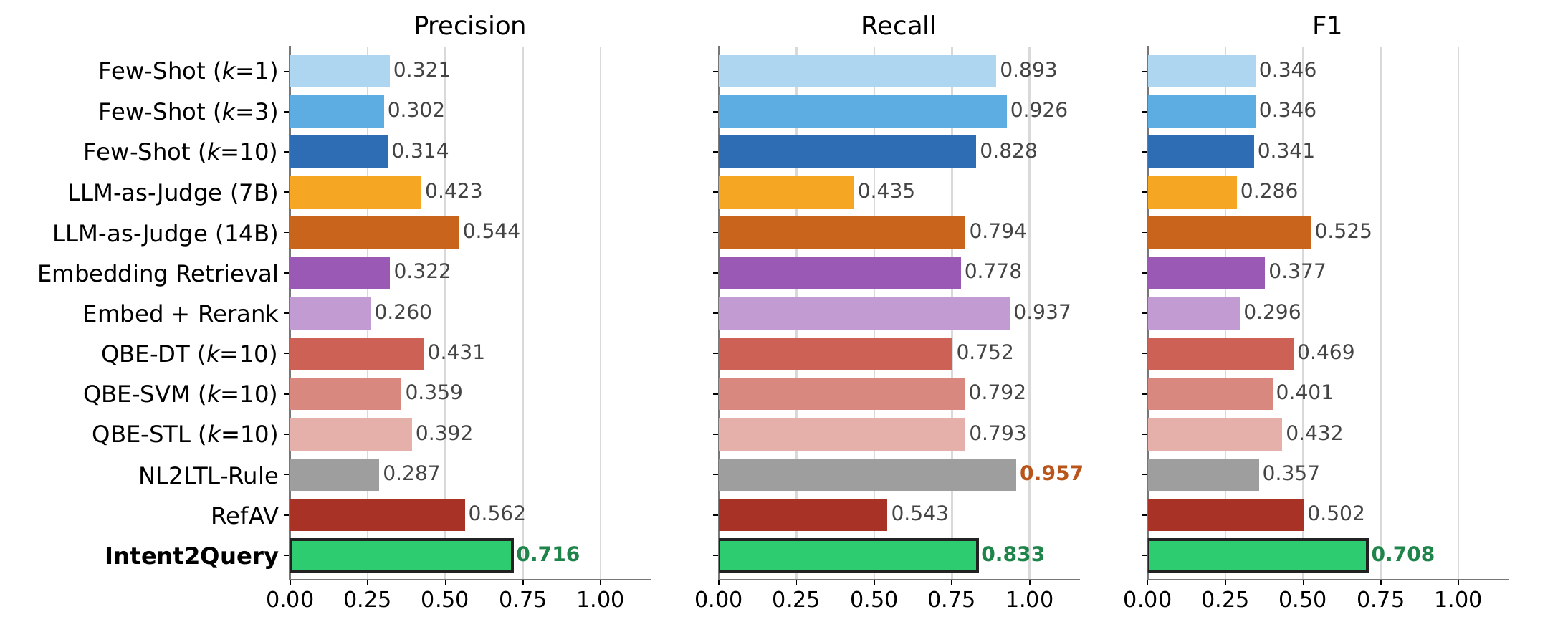}
    \caption{LADDMS: Precision, Recall and F1 on its 251 Medium and Hard queries for all twelve baselines and \inq{}.}
    \label{fig:medhard_laddms}
\end{figure*}

\paragraph{Across difficulty levels and methods discussion.}
Table~\ref{tab:retrieval_prf} shows that \inq{} achieves the highest overall F1, $0.738$, with a 95\% confidence interval $[0.705,0.768]$ that does not overlap with that of the strongest baselines: 14B LLM judge ($0.573$, $[0.521, 0.625]$) and RefAV ($0.569$, $[0.524,0.613]$). \inq{} is significantly better than the strongest baseline on Medium and Hard queries in term of precision and F1 (Figure~\ref{fig:medhard_laddms}), and the advantage is largest on Hard queries (F1 $0.652$ versus $0.439$ for RefAV), where temporal composition, multi-agent reasoning, and map-aware constraints are most important; on Easy queries, RefAV is level with it ($0.910$ versus $0.892$, not significant). Few-Shot, Embed\,+\,Rerank, and NL2LTL-Rule attain high recall but much lower precision, highlighting the value of typed and map-aware semantics. 
Oracle programs achieve higher overall F1 and consistently higher precision, while parsed queries achieve higher recall by being less restrictive than the gold programs. On the 30 expert-written queries Q01--Q30, \inq{} reaches an F1 of $0.753$ against $0.706$ for a frontier LLM judge (Claude Opus 5.5), with higher recall at every difficulty level; the paired difference ($+0.047$, 95\% CI $[-0.082,0.163]$) is not significant.

\begin{table*}[h]
\centering\tiny
\setlength{\tabcolsep}{3.6pt}
\renewcommand{\arraystretch}{1.2}
\caption{Cross-dataset Retrieval Performance.}
\label{tab:cross_dataset}
\begin{tabular}{l ccc ccc ccc}
\toprule
& \multicolumn{3}{c}{\textbf{LADDMS} (300 queries)}
& \multicolumn{3}{c}{\textbf{NGSIM} (86 queries)}
& \multicolumn{3}{c}{\textbf{INTERACTION} (200 queries)} \\
\cmidrule(lr){2-4} \cmidrule(lr){5-7} \cmidrule(lr){8-10}
Method & P & R & F1 & P & R & F1 & P & R & F1 \\
\midrule
Few-Shot ($k{=}1$) & $0.355$ & $0.879$ & $0.371_{\textcolor{cilo}{-0.034}}^{\textcolor{cihi}{+0.034}}$ & $0.927$ & $0.978$ & $0.943_{\textcolor{cilo}{-0.038}}^{\textcolor{cihi}{+0.029}}$ & $0.258$ & $0.580$ & $0.316_{\textcolor{cilo}{-0.048}}^{\textcolor{cihi}{+0.049}}$ \\
Few-Shot ($k{=}3$) & $0.335$ & $0.918$ & $0.372_{\textcolor{cilo}{-0.036}}^{\textcolor{cihi}{+0.037}}$ & $0.927$ & $0.967$ & $0.943_{\textcolor{cilo}{-0.038}}^{\textcolor{cihi}{+0.029}}$ & $0.250$ & $0.538$ & $0.300_{\textcolor{cilo}{-0.048}}^{\textcolor{cihi}{+0.049}}$ \\
Few-Shot ($k{=}10$) & $0.349$ & $0.827$ & $0.364_{\textcolor{cilo}{-0.038}}^{\textcolor{cihi}{+0.039}}$ & $0.925$ & $0.967$ & $0.941_{\textcolor{cilo}{-0.038}}^{\textcolor{cihi}{+0.030}}$ & $0.220$ & $0.369$ & $0.250_{\textcolor{cilo}{-0.047}}^{\textcolor{cihi}{+0.048}}$ \\
\midrule
LLM-as-Judge (7B) & $0.473$ & $0.460$ & $0.335_{\textcolor{cilo}{-0.055}}^{\textcolor{cihi}{+0.056}}$ & $0.820$ & $0.451$ & $0.504_{\textcolor{cilo}{-0.086}}^{\textcolor{cihi}{+0.086}}$ & $0.317$ & $0.269$ & $0.234_{\textcolor{cilo}{-0.043}}^{\textcolor{cihi}{+0.046}}$ \\
LLM-as-Judge (14B) & $0.591$ & $0.803$ & $0.573_{\textcolor{cilo}{-0.052}}^{\textcolor{cihi}{+0.052}}$ & $0.954$ & $0.914$ & $0.912_{\textcolor{cilo}{-0.049}}^{\textcolor{cihi}{+0.040}}$ & $0.346$ & $0.564$ & $0.377_{\textcolor{cilo}{-0.052}}^{\textcolor{cihi}{+0.053}}$ \\
\midrule
Embedding Retrieval & $0.361$ & $0.769$ & $0.409_{\textcolor{cilo}{-0.036}}^{\textcolor{cihi}{+0.037}}$ & $0.906$ & $0.962$ & $0.924_{\textcolor{cilo}{-0.050}}^{\textcolor{cihi}{+0.041}}$ & $0.280$ & $0.598$ & $0.333_{\textcolor{cilo}{-0.050}}^{\textcolor{cihi}{+0.051}}$ \\
Embed\,+\,Rerank & $0.298$ & $0.935$ & $0.330_{\textcolor{cilo}{-0.037}}^{\textcolor{cihi}{+0.038}}$ & $0.918$ & $0.970$ & $0.937_{\textcolor{cilo}{-0.045}}^{\textcolor{cihi}{+0.035}}$ & $0.268$ & $0.595$ & $0.325_{\textcolor{cilo}{-0.048}}^{\textcolor{cihi}{+0.050}}$ \\
\midrule
QBE-DT ($k{=}10$) & $0.457$ & $0.756$ & $0.493_{\textcolor{cilo}{-0.041}}^{\textcolor{cihi}{+0.041}}$ & $0.240$ & $0.211$ & $0.223_{\textcolor{cilo}{-0.079}}^{\textcolor{cihi}{+0.085}}$ & $0.234$ & $0.256$ & $0.238_{\textcolor{cilo}{-0.050}}^{\textcolor{cihi}{+0.052}}$ \\
QBE-SVM ($k{=}10$) & $0.380$ & $0.790$ & $0.420_{\textcolor{cilo}{-0.041}}^{\textcolor{cihi}{+0.042}}$ & $0.230$ & $0.181$ & $0.200_{\textcolor{cilo}{-0.071}}^{\textcolor{cihi}{+0.077}}$ & $0.213$ & $0.240$ & $0.215_{\textcolor{cilo}{-0.045}}^{\textcolor{cihi}{+0.047}}$ \\
QBE-STL ($k{=}10$) & $0.415$ & $0.796$ & $0.453_{\textcolor{cilo}{-0.042}}^{\textcolor{cihi}{+0.043}}$ & $0.237$ & $0.228$ & $0.232_{\textcolor{cilo}{-0.080}}^{\textcolor{cihi}{+0.089}}$ & $0.249$ & $0.289$ & $0.261_{\textcolor{cilo}{-0.054}}^{\textcolor{cihi}{+0.056}}$ \\
\midrule
NL2LTL-Rule & $0.328$ & $0.947$ & $0.394_{\textcolor{cilo}{-0.038}}^{\textcolor{cihi}{+0.039}}$ & $0.932$ & $0.988$ & $0.951_{\textcolor{cilo}{-0.038}}^{\textcolor{cihi}{+0.029}}$ & $0.296$ & $0.618$ & $0.359_{\textcolor{cilo}{-0.051}}^{\textcolor{cihi}{+0.051}}$ \\
RefAV & $0.623$ & $0.606$ & $0.569_{\textcolor{cilo}{-0.045}}^{\textcolor{cihi}{+0.044}}$ & $0.850$ & $0.834$ & $0.834_{\textcolor{cilo}{-0.076}}^{\textcolor{cihi}{+0.067}}$ & $0.327$ & $0.400$ & $0.329_{\textcolor{cilo}{-0.056}}^{\textcolor{cihi}{+0.058}}$ \\
\midrule
\textbf{\inq{}} & $\mathbf{0.744}$ & $\mathbf{0.853}$ & $\mathbf{0.738}_{\textcolor{cilo}{-0.032}}^{\textcolor{cihi}{+0.031}}$ & $\mathbf{0.957}$ & $\mathbf{0.986}$ & $\mathbf{0.966}_{\textcolor{cilo}{-0.035}}^{\textcolor{cihi}{+0.025}}$ & $\mathbf{0.408}$ & $\mathbf{0.493}$ & $\mathbf{0.392}_{\textcolor{cilo}{-0.055}}^{\textcolor{cihi}{+0.055}}$ \\
\bottomrule
\end{tabular}
\end{table*}

\paragraph{Across datasets discussion.}
Table~\ref{tab:cross_dataset} shows that \inq{} achieves the highest F1 on all three datasets, while the strongest baseline changes across them: 14B LLM judge on LADDMS ($0.573$ versus $0.738$), NL2LTL-Rule on NGSIM ($0.951$ versus $0.966$), and the 14B LLM judge on INTERACTION ($0.377$ versus $0.392$). \inq{} is significantly better than every baseline on LADDMS and NGSIM; on INTERACTION it is significantly better than every baseline except the 14B judge, with which it is statistically tied (paired difference $+0.014$, 95\% CI $[-0.011,0.040]$). The margin is smaller on NGSIM because its vehicle-only, map-free setting removes many of the typed and map-aware cases where \inq{} provides the largest benefit, and on INTERACTION because 75 of its 200 intents have no relevant scene among its 51 scenes, which caps macro-F1 at $0.625$ for every method. These results indicate that the structured representation generalizes more consistently across domains than learned retrieval baselines (Neural retrieval and Query-by-example methods).

\paragraph{Ranking quality discussion on LADDMS.}
Table~\ref{tab:ranking_quality} further shows that, apart from the frontier LLM judge discussed below, \inq{} provides the strongest ranking quality, with the highest Precision@10 and nDCG@10 at every difficulty level. Its overall nDCG@10 is $0.787$ against $0.635$ for RefAV (paired difference $+0.153$, 95\% CI $[0.109,0.196]$); the LLM judges reach $0.690$ (7B) and $0.728$ (14B) while still underperform than \inq{}. On the same 30 queries Q01--Q30, the Opus 5.5 judge, which ranks scenes by its stated confidence, ranks better than \inq{}, with nDCG@10 of $0.912$ against $0.782$ (paired difference $-0.130$, 95\% CI $[-0.237,-0.037]$). The gain in nDCG@10 is especially important because methods that produce only binary matches can achieve high recall while failing to rank the most relevant scenes near the top. Recall@10 is small for every method because a median LADDMS query has 61 relevant scenes. Table~\ref{tab:ranking_depth} shows that the recall of \inq{} grows with depth, to $0.600$ at depth 100 and $0.853$ over its full output.

\begin{table*}[h]
\centering\tiny
\setlength{\tabcolsep}{3pt}
\renewcommand{\arraystretch}{1.15}
\caption{Ranking quality on LADDMS across query difficulty levels and methods.}
\label{tab:ranking_quality}
\begin{tabular}{l cccc cccc cccc}
\toprule
& \multicolumn{4}{c}{\textbf{Precision@10}} & \multicolumn{4}{c}{\textbf{Recall@10}}
& \multicolumn{4}{c}{\textbf{nDCG@10}} \\
\cmidrule(lr){2-5} \cmidrule(lr){6-9} \cmidrule(lr){10-13}
Method & Easy & Med & Hard & Overall & Easy & Med & Hard & Overall & Easy & Med & Hard & Overall \\
\midrule
Few-Shot ($k{=}1$) & $0.736$ & $0.630$ & $0.414$ & $0.542$ & $0.074$ & $0.070$ & $0.090$ & $0.080$ & $0.746$ & $0.647$ & $0.443$ & $0.564_{\textcolor{cilo}{-0.038}}^{\textcolor{cihi}{+0.038}}$ \\
Few-Shot ($k{=}3$) & $0.792$ & $0.685$ & $0.476$ & $0.601$ & $0.093$ & $0.088$ & $0.121$ & $0.105$ & $0.802$ & $0.704$ & $0.504$ & $0.623_{\textcolor{cilo}{-0.039}}^{\textcolor{cihi}{+0.039}}$ \\
Few-Shot ($k{=}10$) & $0.805$ & $0.699$ & $0.455$ & $0.598$ & $0.125$ & $0.093$ & $0.116$ & $0.109$ & $0.828$ & $0.714$ & $0.471$ & $0.614_{\textcolor{cilo}{-0.047}}^{\textcolor{cihi}{+0.046}}$ \\
\midrule
LLM-as-Judge (7B) & $0.863$ & $0.737$ & $0.551$ & $0.666$ & $0.183$ & $0.133$ & $0.213$ & $0.180$ & $0.871$ & $0.763$ & $0.579$ & $0.690_{\textcolor{cilo}{-0.062}}^{\textcolor{cihi}{+0.061}}$ \\
LLM-as-Judge (14B) & $0.887$ & $0.751$ & $0.584$ & $0.691$ & $0.201$ & $0.141$ & $0.227$ & $0.193$ & $0.912$ & $0.774$ & $0.636$ & $0.728_{\textcolor{cilo}{-0.067}}^{\textcolor{cihi}{+0.063}}$ \\
LLM-as-Judge (Opus 5.5)$^{\dagger}$ & $1.000$ & $0.956$ & $0.800$ & $0.893$ & $0.070$ & $0.154$ & $0.238$ & $0.173$ & $1.000$ & $0.987$ & $0.820$ & $0.912_{\textcolor{cilo}{-0.075}}^{\textcolor{cihi}{+0.061}}$ \\
\midrule
Embedding Retrieval & $0.684$ & $0.528$ & $0.262$ & $0.424$ & $0.075$ & $0.071$ & $0.063$ & $0.068$ & $0.686$ & $0.537$ & $0.262$ & $0.428_{\textcolor{cilo}{-0.044}}^{\textcolor{cihi}{+0.045}}$ \\
Embed\,+\,Rerank & $0.735$ & $0.644$ & $0.437$ & $0.558$ & $0.069$ & $0.089$ & $0.119$ & $0.101$ & $0.746$ & $0.657$ & $0.452$ & $0.572_{\textcolor{cilo}{-0.042}}^{\textcolor{cihi}{+0.041}}$ \\
\midrule
QBE-DT ($k{=}10$) & $0.578$ & $0.550$ & $0.313$ & $0.439$ & $0.071$ & $0.052$ & $0.061$ & $0.059$ & $0.570$ & $0.543$ & $0.307$ & $0.432_{\textcolor{cilo}{-0.040}}^{\textcolor{cihi}{+0.041}}$ \\
QBE-SVM ($k{=}10$) & $0.656$ & $0.677$ & $0.438$ & $0.557$ & $0.072$ & $0.074$ & $0.107$ & $0.089$ & $0.675$ & $0.689$ & $0.451$ & $0.571_{\textcolor{cilo}{-0.045}}^{\textcolor{cihi}{+0.045}}$ \\
QBE-STL ($k{=}10$) & $0.577$ & $0.586$ & $0.355$ & $0.472$ & $0.036$ & $0.041$ & $0.062$ & $0.050$ & $0.587$ & $0.589$ & $0.365$ & $0.480_{\textcolor{cilo}{-0.045}}^{\textcolor{cihi}{+0.045}}$ \\
\midrule
NL2LTL-Rule & $0.547$ & $0.414$ & $0.197$ & $0.330$ & $0.033$ & $0.038$ & $0.023$ & $0.030$ & $0.547$ & $0.416$ & $0.198$ & $0.331_{\textcolor{cilo}{-0.038}}^{\textcolor{cihi}{+0.040}}$ \\
RefAV & $0.914$ & $0.694$ & $0.453$ & $0.612$ & $0.147$ & $0.121$ & $0.137$ & $0.133$ & $0.919$ & $0.710$ & $0.485$ & $0.635_{\textcolor{cilo}{-0.044}}^{\textcolor{cihi}{+0.043}}$ \\
\midrule
\textbf{\inq{}} & $\mathbf{0.957}$ & $\mathbf{0.790}$ & $\mathbf{0.684}$ & $\mathbf{0.766}$ & $\mathbf{0.154}$ & $\mathbf{0.189}$ & $\mathbf{0.252}$ & $\mathbf{0.214}$ & $\mathbf{0.957}$ & $\mathbf{0.802}$ & $\mathbf{0.720}$ & $\mathbf{0.787}_{\textcolor{cilo}{-0.034}}^{\textcolor{cihi}{+0.032}}$ \\
\bottomrule
\multicolumn{13}{l}{$^{\dagger}$Evaluated only on the subset Q01--Q30, the 30 expert-written queries (7 Easy, 9 Medium, 14 Hard).} \\
\end{tabular}
\end{table*}

\begin{table*}[h]
\centering\tiny
\setlength{\tabcolsep}{3pt}
\renewcommand{\arraystretch}{1.15}
\caption{Ranking quality of \inq{} at depth on LADDMS.}
\label{tab:ranking_depth}
\begin{tabular}{l cccc cccc cccc}
\toprule
& \multicolumn{4}{c}{\textbf{Precision}} & \multicolumn{4}{c}{\textbf{Recall}} & \multicolumn{4}{c}{\textbf{nDCG}} \\
\cmidrule(lr){2-5} \cmidrule(lr){6-9} \cmidrule(lr){10-13}
Depth & \shortstack{Easy\\(49)} & \shortstack{Med\\(105)} & \shortstack{Hard\\(146)} & \shortstack{Overall\\(300)} & \shortstack{Easy\\(49)} & \shortstack{Med\\(105)} & \shortstack{Hard\\(146)} & \shortstack{Overall\\(300)} & \shortstack{Easy\\(49)} & \shortstack{Med\\(105)} & \shortstack{Hard\\(146)} & \shortstack{Overall\\(300)} \\
\midrule
@10 & $0.957$ & $0.790$ & $0.684$ & $0.766$ & $0.154$ & $0.189$ & $0.252$ & $0.214$ & $0.957$ & $0.802$ & $0.720$ & $0.787$ \\
@20 & $0.922$ & $0.751$ & $0.652$ & $0.731$ & $0.261$ & $0.292$ & $0.402$ & $0.340$ & $0.959$ & $0.814$ & $0.740$ & $0.802$ \\
@50 & $0.805$ & $0.685$ & $0.526$ & $0.627$ & $0.381$ & $0.430$ & $0.582$ & $0.496$ & $0.944$ & $0.839$ & $0.772$ & $0.824$ \\
@100 & $0.726$ & $0.614$ & $0.417$ & $0.536$ & $0.488$ & $0.535$ & $0.684$ & $0.600$ & $0.937$ & $0.853$ & $0.792$ & $0.837$ \\
\midrule
Full output & $0.884$ & $0.764$ & $0.682$ & $0.744$ & $0.958$ & $0.915$ & $0.773$ & $0.853$ & $0.974$ & $0.925$ & $0.863$ & $0.903$ \\
\bottomrule
\end{tabular}
\end{table*}

\section{Conclusion}
\label{sec:conclusion}

We presented \inq{}, which translates natural-language intent into typed, map-aware DSL programs and executes them under STL robustness semantics. Across 300 intents, twelve baselines and three corpora, it achieves the highest retrieval F1 on every corpus without labeled examples or fine-tuning, with the largest gains on medium and hard queries (0.708 vs.\ 0.525 for the strongest baseline). On 30 expert-written queries, it also reaches higher F1 than a frontier LLM judge (Claude Opus 5.5; 0.753 vs.\ 0.706) at no API cost and 11.4\,s per query, versus \$1.71 and 270\,s for the judge. Each retrieved scene comes with an auditable robustness score and witness, making \inq{} a practical basis for scenario mining in large driving logs; Appendix~\ref{app:limitations} discusses its limitations.

\clearpage
\newpage

\section*{Acknowledgements}
This work was supported in part by the National Science Foundation (NSF) under Grant Nos. 2434400, 2443803 and 2427711.

\subsection*{AI use statement}

In this work, we did not use generative AI tools for tasks requiring mandatory disclosure, including research methodology design, hypothesis formulation, theoretical development, implementation of the proposed method, dataset construction, result interpretation, or qualitative analysis. We used generative AI tools only for tasks for which disclosure is recommended: grammar and readability editing, assistance with formatting and compiling \LaTeX{} tables, and identifying potentially relevant baseline methods during literature search. All AI-assisted text, tables, and literature suggestions were manually reviewed by the authors; baseline methods and associated claims were independently verified against the original papers before inclusion. We take responsibility for the final content of this work, including all text, claims, citations, and artifacts produced with the aid of generative AI.

\bibliography{iclr2027_conference}
\bibliographystyle{iclr2027_conference}

\appendix
\section{Full Signal and Predicate Definitions}
\label{app:signals_predicates}

\subsection{Notations}

Tables~\ref{tab:notation} and~\ref{tab:notation-signals} provide a comprehensive reference to all notations used throughout the paper, covering the scene model, query semantics, and the DSL's signals, predicates, and event macros.

\begin{table}[h]
\centering
\caption{Core notation summary for Intent2Query.}
\label{tab:notation}
\renewcommand{\arraystretch}{1.15}
\resizebox{\linewidth}{!}{
\begin{tabular}{@{}ll@{}}
\toprule
\textbf{Symbol} & \textbf{Description} \\
\midrule
\multicolumn{2}{l}{\textit{Scene model}} \\
\midrule
$\mathcal{D} = \{\sigma_1,\ldots,\sigma_N\}$ & Corpus of multi-agent trajectory scenes \\
$\sigma = (\mathcal{A}, \mathcal{Z}, \tau, \mathbf{y})$ & A scene (finite multi-agent trajectory trace) \\
$\mathcal{A} = \{a_1,\ldots,a_M\}$ & Finite set of agents in a scene \\
$\mathcal{Z}$ & Set of map zones in a scene \\
$\tau = (t_0,\ldots,t_T)$ & Discrete time grid \\
$\mathbf{y}(a,t)$ & Continuous state (position, velocity, \ldots) of agent $a$ at time $t$ \\
$\mathcal{T} = \{\textsc{Vehicle},\textsc{Pedestrian},\textsc{Cyclist},\ldots\}$ & Set of agent semantic types \\
$\mathrm{type}(a) \in \mathcal{T}$ & Semantic type of agent $a$ \\
$\mathrm{geom}(z) \subset \mathbb{R}^2$ & Polygonal geometry of zone $z$ \\
\midrule
\multicolumn{2}{l}{\textit{Natural language to executable queries}} \\
\midrule
$\ell$ & Natural language (NL) intent \\
$p$ & Semantic parser, $q = p(\ell)$ \\
$\mathcal{L} = (\mathcal{T},\mathcal{X},\mathcal{S},\mathcal{R},\mathcal{M},\mathcal{E},\Phi,\rho)$ & Spatiotemporal multi-agent query DSL \\
$q = \exists \mathcal{X}[\mathcal{D}].\,\phi$ & DSL query: typed variables and a temporal formula \\
$\mathcal{X} = \{x_1,\ldots,x_n\}$ & Set of typed agent variables \\
$x : \tau_x$ with $\tau_x \in \mathcal{T}$ & A typed variable declaration \\
$\nu : \mathcal{X} \to \mathcal{A}$ & Variable assignment binding query variables to agents \\
$\phi$ & Temporal logic formula over typed variables \\
\midrule
\multicolumn{2}{l}{\textit{Semantics and retrieval}} \\
\midrule
$(\sigma,\nu,t)\models\phi$ & Boolean satisfaction relation \\
$\rho(\sigma,\nu,\phi,t) \in \mathbb{R}\cup\{\pm\infty\}$ & Quantitative robustness score \\
$\kappa > 0$ & Robustness constant for Boolean predicates \\
$\mathrm{Score}(\sigma,q) = \max_{\nu}\max_{t\in\tau}\rho(\sigma,\nu,\phi,t)$ & Scene-level robustness score \\
$\sigma\models q \iff \mathrm{Score}(\sigma,q) > 0$ & Scene-level satisfaction \\
$\mathcal{O}_{r}(x) = \{\sigma \in \mathcal{D} \mid Score(\sigma, q) > 0\}$ & Retrieval objective\\
\midrule
\multicolumn{2}{l}{\textit{Grammar-constrained semantic parsing}} \\
\midrule
$f_\theta$ & Neural parser with parameters $\theta$ \\
$\mathcal{G}$ & DSL grammar used to constrain decoding \\
$\hat{z} = f_\theta(\ell;\mathcal{G})$ & Grammar-conditioned structured output \\
$\mathcal{N}$ & Normalization step \\
$\mathcal{R}^D$ & Deterministic repair step \\
$\mathcal{V}$ & Grammar- and DSL-level validation step \\
$z^\star = \mathcal{V}(\mathcal{R}_D(\mathcal{N}(\hat{z})))$ & Final validated, executable program \\
\bottomrule
\end{tabular}
}
\end{table}

\begin{table}[h]
\centering
\caption{Continuous signals, predicates, and event macros in the Intent2Query DSL.}
\label{tab:notation-signals}
\renewcommand{\arraystretch}{1.15}
\resizebox{\linewidth}{!}{
\begin{tabular}{@{}ll@{}}
\toprule
\textbf{Symbol} & \textbf{Description} \\
\midrule
\multicolumn{2}{l}{\textit{Unary continuous signals (over agent $x$ at time $t$)}} \\
\midrule
$\mathrm{pos}(x,t) \in \mathbb{R}^2$ & Position (auxiliary; not a DSL signal) \\
$\mathrm{vel}(x,t) \in \mathbb{R}^2$ & Velocity (auxiliary; not a DSL signal) \\
$\mathrm{heading}(x,t) \in [0,360)$ & Heading angle in degrees, clockwise from north \\
$\mathrm{speed}(x,t) = \|\mathrm{vel}(x,t)\|_2 \in \mathbb{R}$ & Speed (Euclidean norm of velocity; magnitude) \\
$\mathrm{accel}(x,t) \in \mathbb{R}$ & Acceleration (finite-difference of speed) \\
$\mathrm{yaw\_rate}(x,t) \in \mathbb{R}$ & Yaw rate, positive for left (counter-clockwise) turns \\
\midrule
\multicolumn{2}{l}{\textit{Pairwise continuous signals (over $x_i, x_j$ at time $t$)}} \\
\midrule
$\mathrm{distance}(x_i,x_j,t) \in \mathbb{R}$ & Euclidean distance between agents \\
$\mathrm{rel\_vel}(x_i,x_j,t) \in \mathbb{R}^2$ & Relative velocity (auxiliary; not a DSL signal) \\
$\mathrm{closing\_speed}(x_i,x_j,t) \in \mathbb{R}$ & Closing speed (signed rate of distance decrease; positive when approaching) \\
$\mathrm{ttc}(x_i,x_j,t) \in \mathbb{R}\cup\{+\infty\}$ & Time-to-collision \\
\midrule
\multicolumn{2}{l}{\textit{Geometric relation predicates $\mathcal{R}$}} \\
\midrule
$\mathrm{near}(x_i,x_j,t)$ & Distance below threshold $\delta_{\mathrm{near}}$ \\
$\mathrm{approaching}(x_i,x_j,t)$ & Closing speed at least $\delta_{\mathrm{app}}$ \\
$\mathrm{conflict\_proximity}(x_i,x_j,t)$ & Distance $\le \delta_d$ and TTC $\le \delta_{\mathrm{ttc}}$ \\
$\mathrm{ahead\_of}(x_i,x_j,t)$, $\mathrm{behind}(x_i,x_j,t)$ & $x_j$ in the forward / rear half-plane of $x_i$ for a fraction $\ge \eta$ of their common window \\
$\mathrm{follow}(x_i,x_j,t)$ & $x_i$ follows $x_j$: $x_j$ ahead, within $d_f$, similar heading and speed \\
\midrule
\multicolumn{2}{l}{\textit{Map-aware predicates $\mathcal{M}$}} \\
\midrule
$\mathrm{inside}(x,z,t) := [\mathrm{pos}(x,t) \in \mathrm{geom}(z)]$ & Agent $x$ lies inside zone $z$ \\
$\mathrm{inside}(x,t;k)$ & $\exists z$ with $\mathrm{type}(z)=k$ and $\mathrm{inside}(x,z,t)$ (zone type $k$ as a parameter) \\
$\mathrm{in\_crosswalk}(x,t)$ & $\exists z$ with $\mathrm{type}(z)=\textsf{xwalk}$ and $\mathrm{inside}(x,z,t)$ \\
$\mathrm{in\_sidewalk}(x,t)$ & $\exists z$ with $\mathrm{type}(z)=\textsf{sidewalk}$ and $\mathrm{inside}(x,z,t)$ \\
$\mathrm{in\_pedwait}(x,t)$ & $\exists z$ with $\mathrm{type}(z)=\textsf{pedwait}$ and $\mathrm{inside}(x,z,t)$ \\
$\mathrm{on\_stopbar}(x,t)$ & $\exists z$ with $\mathrm{type}(z)=\textsf{stopbar}$ and $\mathrm{inside}(x,z,t)$ \\
\midrule
\multicolumn{2}{l}{\textit{Interaction event macros $\mathcal{E}$}} \\
\midrule
$\mathrm{moving}(x)$, $\mathrm{stop}(x)$ & Speed above $\epsilon_m$ / below $\epsilon_s$ \\
$\mathrm{accelerating}(x)$ & Acceleration $\ge \alpha_{+}$ \\
$\mathrm{decelerating}(x)$, $\mathrm{hard\_brake}(x)$ & Acceleration $< -\alpha$ / $\le -\beta$ \\
$\mathrm{turn\_left}(x)$, $\mathrm{turn\_right}(x)$ & Yaw rate $\ge \theta_L$ / $\le -\theta_R$ within $[0,T]$ \\
$\mathrm{near\_miss}(x_i,x_j)$ & Distance $\le d_{\mathrm{nm}}$ and TTC $\le \tau_{\mathrm{nm}}$ within $[0,T]$ \\
$\mathrm{follow\_geom}(x_i,x_j)$ & Distance $\le d_{\mathrm{fg}}$ and closing speed $\ge c_{\mathrm{fg}}$ throughout $[0,T]$ \\
$\mathrm{cross\_from\_sidewalk}(x)$ & $\mathrm{in\_sidewalk}(x)\,\mathcal{U}_{[0,T]}\,\mathrm{in\_crosswalk}(x)$ \\
$\mathrm{enter\_crosswalk}(x)$, $\mathrm{exit\_crosswalk}(x)$ & Moves into / out of a crosswalk within $[0,T]$ \\
$\mathrm{leave\_pedwait}(x)$ & Leaves a pedestrian waiting zone within $[0,T]$ \\
$\mathrm{approach\_stopbar}(x)$ & $\Diamond_{[0,T]}\bigl(\mathrm{on\_stopbar}(x) \wedge \mathrm{moving}(x)\bigr)$ \\
$\mathrm{stop\_at\_stopbar}(x)$ & $\Diamond_{[0,T]}\bigl(\mathrm{on\_stopbar}(x) \wedge \mathrm{stop}(x)\bigr)$ \\
$\mathrm{yield\_to}(x_i,x_j)$ & Vehicle $x_i$ yields to pedestrian $x_j$ (Appendix~\ref{app:macros}) \\
\bottomrule
\end{tabular}}
\end{table}

This section provides the complete formal definitions of continuous signals $\mathcal{S}$, geometric predicates $\mathcal{R}$, map-aware predicates $\mathcal{M}$, and event macros $\mathcal{E}$ used in the DSL. Thresholds are given with their default values, and temporal windows inside macros span the scene horizon $T = 30$\,s.

\subsection{Continuous Signals $\mathcal{S}$}

We define continuous signals over agents and time. Unary signals include
\[
pos(x,t)\in\mathbb{R}^2,\quad
vel(x,t)\in\mathbb{R}^2,
\]
\[
heading(x,t)\in[0,360),\quad
speed(x,t)=\|vel(x,t)\|_2\in\mathbb{R},
\]
\[
accel(x,t)\approx \frac{speed(x,t+\Delta t)-speed(x,t)}{\Delta t}\in\mathbb{R},
\]
\[
yaw\_rate(x,t)\approx 
-\frac{\mathrm{unwrap}(heading(x,t+\Delta t)-heading(x,t))}{\Delta t}
\in\mathbb{R}.
\]
The heading is in degrees clockwise from north (the $+y$ axis of the scene frame), so the unit forward vector is $f(x,t)=(\sin heading(x,t),\cos heading(x,t))$. Because the heading grows clockwise, the minus sign makes $yaw\_rate$ positive for left (counter-clockwise) turns.

Pairwise signals include
\[
distance(x_i,x_j,t)=\|pos(x_i,t)-pos(x_j,t)\|_2,
\]
\[
rel\_vel(x_i,x_j,t)=vel(x_i,t)-vel(x_j,t),
\]
\[
closing\_speed(x_i,x_j,t)\approx
-\frac{distance(x_i,x_j,t+\Delta t)-distance(x_i,x_j,t)}{\Delta t},
\]
\[
ttc(x_i,x_j,t)=
\begin{cases}
\dfrac{distance(x_i,x_j,t)}{closing\_speed(x_i,x_j,t)} 
& \text{if } closing\_speed(x_i,x_j,t)>0,\\[6pt]
+\infty & \text{otherwise.}
\end{cases}
\]
The closing speed is signed: positive when the agents approach each other and negative when they separate. Of these signals, $pos$, $vel$ and $rel\_vel$ are auxiliary, not DSL signals.

\subsection{Geometric Relation Predicates $\mathcal{R}$}

Let $\delta_{near},\delta_{app},\delta_d,\delta_{ttc}>0$ be thresholds. We define
\[
near(x,y,t):=[distance(x,y,t)\le \delta_{near}],
\]
\[
approaching(x,y,t):=[closing\_speed(x,y,t)\ge \delta_{app}],
\]
\[
conflict\_proximity(x,y,t):=[distance(x,y,t)\le \delta_d \wedge ttc(x,y,t)\le \delta_{ttc}],
\]
with $\delta_{near}=5$\,m, $\delta_{app}=1$\,m/s, $\delta_d=3$\,m and $\delta_{ttc}=1.5$\,s.

The directional predicates are decided once over the common time window $W(x,y)$ of the two agents and hold either at every $t$ or at none. With the forward offset $fwd(x,y,t)=(pos(y,t)-pos(x,t))^\top f(x,t)$ and $\mathrm{frac}_{t\in W}[\cdot]$ the fraction of samples in $W(x,y)$ that satisfy the condition,
\[
ahead\_of(x,y,t):=\big[\mathrm{frac}_{t'\in W}[fwd(x,y,t')>0]\ge\eta\big],
\]
\[
behind(x,y,t):=\big[\mathrm{frac}_{t'\in W}[fwd(x,y,t')<0]\ge\eta\big],
\]
so $ahead\_of(x,y)$ holds when $y$ is ahead of $x$. The agent $x$ follows $y$ when $y$ is ahead of $x$, close, and moving in a similar direction at a similar speed:
\begin{align*}
follow(x,y,t):=\Big[\mathrm{frac}_{t'\in W}\big[\,&fwd(x,y,t')>0\ \wedge\ distance(x,y,t')\le d_f\\
&\wedge\ f(x,t')^\top f(y,t')\ge\cos\theta_f\\
&\wedge\ \tfrac{|speed(x,t')-speed(y,t')|}{\max(speed(x,t'),\,speed(y,t'),\,10^{-3})}\le s_f\,\big]\ge\eta_f\Big],
\end{align*}
with $\eta=0.6$, $d_f=25$\,m, $\theta_f=45^\circ$, $s_f=0.8$ and $\eta_f=0.4$.

The DSL has no $left\_of$, $right\_of$ or $collision$ predicate. An intent such as ``a cyclist is beside a vehicle on the left'' is expressed with $near$, and ``without collision'' with $\neg conflict\_proximity$ or, inside $yield\_to$, a minimum separation.

\subsection{Map-aware Predicates $\mathcal{M}$}

Let $Z_i$ denote the set of polygonal zones for intersection $i$. For a zone $z\in Z_i$ with geometry $geom(z)\subset\mathbb{R}^2$, define
\[
inside(x,z,t):=[pos(x,t)\in geom(z)].
\]
The DSL predicate $inside$ takes a zone type $k$ as a parameter, $inside(x,t;k):=\exists z\in Z_i \text{ s.t. } type(z)=k\wedge inside(x,z,t)$.

We define semantic predicates:
\[
in\_crosswalk(x,t) := \exists z\in Z_i \text{ s.t. } type(z)=\texttt{xwalk}\wedge inside(x,z,t),
\]
\[
in\_sidewalk(x,t) := \exists z\in Z_i \text{ s.t. } type(z)=\texttt{sidewalk}\wedge inside(x,z,t),
\]
\[
in\_pedwait(x,t) := \exists z\in Z_i \text{ s.t. } type(z)=\texttt{pedwait}\wedge inside(x,z,t),
\]
\[
on\_stopbar(x,t) := \exists z\in Z_i \text{ s.t. } type(z)=\texttt{stopbar}\wedge inside(x,z,t).
\]

\subsection{Interaction Event Macros $\mathcal{E}$}
\label{app:macros}

Unary motion events:
\[
moving(x):=[speed(x,t)>\epsilon_m],\quad
stop(x):=[speed(x,t)\le \epsilon_s],
\]
\[
accelerating(x):=[accel(x,t)\ge \alpha_{+}],
\]
\[
decelerating(x):=[accel(x,t)<-\alpha],\quad
hard\_brake(x):=[accel(x,t)\le -\beta],
\]
with $\epsilon_m=\epsilon_s=0.5$\,m/s, $\alpha_{+}=\alpha=1$\,m/s$^2$ and $\beta=2.5$\,m/s$^2$.

Turning events:
\[
turn\_left(x):=\Diamond_{[0,T]}(yaw\_rate(x)\ge \theta_L),\quad
turn\_right(x):=\Diamond_{[0,T]}(yaw\_rate(x)\le -\theta_R),
\]
with $\theta_L=\theta_R=25$\,deg/s; since $yaw\_rate$ is positive for counter-clockwise rotation, $turn\_left$ detects left turns.

Pairwise safety and following events:
\[
near\_miss(x_i,x_j):=\Diamond_{[0,T]}(distance(x_i,x_j)\le d_{nm}\wedge ttc(x_i,x_j)\le \tau_{nm}),
\]
\[
follow\_geom(x_i,x_j):=\Box_{[0,T]}(distance(x_i,x_j)\le d_{fg}\wedge closing\_speed(x_i,x_j)\ge c_{fg}),
\]
with $d_{nm}=3$\,m, $\tau_{nm}=1.5$\,s, $d_{fg}=25$\,m and $c_{fg}=0.5$\,m/s.

Map-aware events:
\[
cross\_from\_sidewalk(x):=in\_sidewalk(x)\ \mathcal{U}_{[0,T]}\ in\_crosswalk(x),
\]
\[
enter\_crosswalk(x):=\neg in\_crosswalk(x)\ \mathcal{U}_{[0,T]}\ in\_crosswalk(x),
\]
\[
exit\_crosswalk(x):=in\_crosswalk(x)\ \mathcal{U}_{[0,T]}\ \neg in\_crosswalk(x),
\]
\[
leave\_pedwait(x):=in\_pedwait(x)\ \mathcal{U}_{[0,T]}\ \neg in\_pedwait(x),
\]
\[
approach\_stopbar(x):=\Diamond_{[0,T]}(on\_stopbar(x)\wedge moving(x)),
\]
\[
stop\_at\_stopbar(x):=\Diamond_{[0,T]}(on\_stopbar(x)\wedge stop(x)).
\]

Multi-agent interaction, for a vehicle $x_i$ and a pedestrian $x_j$:
\begin{align*}
yield\_to(x_i,x_j) := \Diamond_{[0,T]}\big(
&approach\_stopbar(x_i)\\
&\wedge\ (in\_pedwait(x_j)\ \mathcal{U}_{[0,T]}\ in\_crosswalk(x_j))\\
&\wedge\ \Diamond_{[0,T]} hard\_brake(x_i)\\
&\wedge\ \Box_{[0,T]}\, (distance(x_i,x_j) > d_{col})
\big),
\end{align*}
with $d_{col}=1$\,m. The last conjunct stands in for ``no collision'': the agents' centroids never come closer than $d_{col}$.

\section{Benchmark Query Mappings}
\label{app:benchmark_mappings}

We list the 30 expert-authored gold NL--DSL mappings, organized into six semantic categories
with five examples per category. These are the intents for which human-written gold DSL exists; the full
300-intent benchmark extends each category to 50. The examples include
paraphrases that vary in lexical choice, syntactic form, and explicitness. In all examples,
temporal horizons and thresholds are configurable; we write them symbolically for brevity.

\paragraph{Difficulty criterion.}
Each intent is tagged \textsc{easy}, \textsc{medium}, or \textsc{hard}. Difficulty is a property
of the target DSL program, not of the English sentence, and is assigned along three axes:

\begin{itemize}
\item \textbf{Binding complexity} --- how many typed variables the program quantifies over, and
      whether their types must be distinguished to avoid over-retrieval.
\item \textbf{Predicate complexity} --- whether a predicate is evaluated pointwise from a
      \emph{directly measured} signal (speed, acceleration, pairwise distance, zone membership),
      is \emph{derived} from relative motion or geometry (closing velocity, relative heading), or
      is \emph{predictive} and requires extrapolating future state (time-to-collision, conflict).
\item \textbf{Compositional depth} --- how many of the three composition dimensions
      (temporal operators, pairwise relations, map grounding) the program combines.
\end{itemize}

The three levels are then defined as follows:

\begin{itemize}
\item \textbf{Easy Query}: a single directly measured predicate over one or two agents,
      with at most one temporal operator and no composition across dimensions.
\item \textbf{Medium Query}: elevated on exactly one axis --- a sequential composition
      ($\mathcal{U}$) of two simple predicates, \emph{or} one derived relational predicate,
      \emph{or} a conjunction of zone membership with a kinematic state.
\item \textbf{Hard Query}: elevated on two or more axes, or requiring a predictive
      predicate. This covers orientation-dependent relations, time-to-collision reasoning,
      composition across two or more of \{temporal, relational, map\}, and event macros that
      expand into multi-agent multi-phase patterns.
\end{itemize}

\paragraph{Unary motion.}
\begin{align*}
\textbf{Q1 }[\textsc{easy}]\textbf{: }&\text{``A vehicle brakes hard.''}\\
&\exists x:\texttt{Vehicle}.\ \Diamond_{[0,T]} hard\_brake(x).\\[3pt]
\textbf{Q2 }[\textsc{easy}]\textbf{: }&\text{``A car makes a sharp stop.''}\\
&\exists x:\texttt{Vehicle}.\ \Diamond_{[0,T]} hard\_brake(x).\\[3pt]
\textbf{Q3 }[\textsc{easy}]\textbf{: }&\text{``A vehicle turns left.''}\\
&\exists x:\texttt{Vehicle}.\ \Diamond_{[0,T]} turn\_left(x).\\[3pt]
\textbf{Q4 }[\textsc{medium}]\textbf{: }&\text{``A vehicle is moving before it stops.''}\\
&\exists x:\texttt{Vehicle}.\ moving(x)\ \mathcal{U}_{[0,T]}\ stop(x).\\[3pt]
\textbf{Q5 }[\textsc{medium}]\textbf{: }&\text{``A vehicle decelerates to a stop.''}\\
&\exists x:\texttt{Vehicle}.\ \Diamond_{[0,T]}(decelerating(x)\ \mathcal{U}_{[0,T]}\ stop(x)).
\end{align*}

\paragraph{Pairwise geometry.}
\begin{align*}
\textbf{Q6 }[\textsc{easy}]\textbf{: }&\text{``A vehicle is near a pedestrian.''}\\
&\exists x_i:\texttt{Vehicle},x_j:\texttt{Pedestrian}.\ \Diamond_{[0,T]} near(x_i,x_j).\\[3pt]
\textbf{Q7 }[\textsc{easy}]\textbf{: }&\text{``A pedestrian is close to a car.''}\\
&\exists x_i:\texttt{Pedestrian},x_j:\texttt{Vehicle}.\ \Diamond_{[0,T]} near(x_i,x_j).\\[3pt]
\textbf{Q8 }[\textsc{medium}]\textbf{: }&\text{``A vehicle approaches another vehicle.''}\\
&\exists x_i:\texttt{Vehicle},x_j:\texttt{Vehicle}.\ \Diamond_{[0,T]} approaching(x_i,x_j).\\[3pt]
\textbf{Q9 }[\textsc{hard}]\textbf{: }&\text{``A cyclist is beside a vehicle on the left.''}\\
&\exists x_i:\texttt{Cyclist},x_j:\texttt{Vehicle}.\ \Diamond_{[0,T]} near(x_i,x_j).\\[3pt]
\textbf{Q10 }[\textsc{medium}]\textbf{: }&\text{``A car is behind another car.''}\\
&\exists x_i:\texttt{Vehicle},x_j:\texttt{Vehicle}.\ \Diamond_{[0,T]} behind(x_i,x_j).
\end{align*}

\paragraph{Safety oriented.}
\begin{align*}
\textbf{Q11 }[\textsc{medium}]\textbf{: }&\text{``A vehicle has a near miss with a pedestrian.''}\\
&\exists x_i:\texttt{Vehicle},x_j:\texttt{Pedestrian}.\ \Diamond_{[0,T]} near\_miss(x_i,x_j).\\[3pt]
\textbf{Q12 }[\textsc{medium}]\textbf{: }&\text{``A car comes dangerously close to a cyclist.''}\\
&\exists x_i:\texttt{Vehicle},x_j:\texttt{Cyclist}.\ \Diamond_{[0,T]} near\_miss(x_i,x_j).\\[3pt]
\textbf{Q13 }[\textsc{hard}]\textbf{: }&\text{``Two vehicles enter a low-TTC conflict.''}\\
&\exists x_i:\texttt{Vehicle},x_j:\texttt{Vehicle}.\ \Diamond_{[0,T]} conflict\_proximity(x_i,x_j).\\[3pt]
\textbf{Q14 }[\textsc{hard}]\textbf{: }&\text{``A pedestrian and a vehicle are in a collision-risk situation.''}\\
&\exists x_i:\texttt{Pedestrian},x_j:\texttt{Vehicle}.\ \Diamond_{[0,T]} conflict\_proximity(x_i,x_j).\\[3pt]
\textbf{Q15 }[\textsc{hard}]\textbf{: }&\text{``A vehicle hard-brakes while close to a pedestrian.''}\\
&\exists x_i:\texttt{Vehicle},x_j:\texttt{Pedestrian}.\ \Diamond_{[0,T]}(hard\_brake(x_i)\wedge near(x_i,x_j)).
\end{align*}

\paragraph{Temporal composition.}
\begin{align*}
\textbf{Q16 }[\textsc{medium}]\textbf{: }&\text{``A vehicle turns left and then stops.''}\\
&\exists x:\texttt{Vehicle}.\ turn\_left(x)\ \mathcal{U}_{[0,T]}\ stop(x).\\[3pt]
\textbf{Q17 }[\textsc{medium}]\textbf{: }&\text{``A car moves, then brakes hard.''}\\
&\exists x:\texttt{Vehicle}.\ moving(x)\ \mathcal{U}_{[0,T]}\ hard\_brake(x).\\[3pt]
\textbf{Q18 }[\textsc{hard}]\textbf{: }&\text{``A vehicle approaches a pedestrian before stopping.''}\\
&\exists x_i:\texttt{Vehicle},x_j:\texttt{Pedestrian}.\ approaching(x_i,x_j)\ \mathcal{U}_{[0,T]}\ stop(x_i).\\[3pt]
\textbf{Q19 }[\textsc{easy}]\textbf{: }&\text{``A vehicle remains stopped for several seconds.''}\\
&\exists x:\texttt{Vehicle}.\ \Diamond_{[0,T]}\Box_{[0,\Delta]} stop(x).\\[3pt]
\textbf{Q20 }[\textsc{hard}]\textbf{: }&\text{``A pedestrian is near a vehicle while the vehicle is braking.''}\\
&\exists x_i:\texttt{Pedestrian},x_j:\texttt{Vehicle}.\ \Diamond_{[0,T]}(near(x_i,x_j)\wedge hard\_brake(x_j)).
\end{align*}

\paragraph{Map-aware zone queries.}
\begin{align*}
\textbf{Q21 }[\textsc{hard}]\textbf{: }&\text{``A pedestrian leaves the waiting zone and enters the crosswalk.''}\\
&\exists x:\texttt{Pedestrian}.\ in\_pedwait(x)\ \mathcal{U}_{[0,T]}\ in\_crosswalk(x).\\[3pt]
\textbf{Q22 }[\textsc{hard}]\textbf{: }&\text{``A pedestrian crosses from the sidewalk into the crosswalk.''}\\
&\exists x:\texttt{Pedestrian}.\ cross\_from\_sidewalk(x).\\[3pt]
\textbf{Q23 }[\textsc{medium}]\textbf{: }&\text{``A vehicle stops at the stop bar.''}\\
&\exists x:\texttt{Vehicle}.\ \Diamond_{[0,T]}(on\_stopbar(x)\wedge stop(x)).\\[3pt]
\textbf{Q24 }[\textsc{easy}]\textbf{: }&\text{``A pedestrian is inside the crosswalk.''}\\
&\exists x:\texttt{Pedestrian}.\ \Diamond_{[0,T]} in\_crosswalk(x).\\[3pt]
\textbf{Q25 }[\textsc{hard}]\textbf{: }&\text{``A vehicle reaches the stop bar before braking.''}\\
&\exists x:\texttt{Vehicle}.\ on\_stopbar(x)\ \mathcal{U}_{[0,T]}\ hard\_brake(x).
\end{align*}

\paragraph{Interaction event macros.}
\begin{align*}
\textbf{Q26 }[\textsc{hard}]\textbf{: }&\text{``A vehicle yields to a pedestrian.''}\\
&\exists x_i:\texttt{Vehicle},x_j:\texttt{Pedestrian}.\ yield\_to(x_i,x_j).\\[3pt]
\textbf{Q27 }[\textsc{hard}]\textbf{: }&\text{``A car slows for a pedestrian entering the crosswalk.''}\\
&\exists x_i:\texttt{Vehicle},x_j:\texttt{Pedestrian}.\ yield\_to(x_i,x_j).\\[3pt]
\textbf{Q28 }[\textsc{hard}]\textbf{: }&\text{``A pedestrian crosses while a vehicle stops at the stop bar.''}\\
&\exists x_i:\texttt{Pedestrian},x_j:\texttt{Vehicle}.\ \Diamond_{[0,T]}(in\_crosswalk(x_i) \\
&\wedge stop\_at\_stopbar(x_j)).\\[3pt]
\textbf{Q29 }[\textsc{hard}]\textbf{: }&\text{``A vehicle gives way as a pedestrian moves from waiting zone into crosswalk.''}\\
&\exists x_i:\texttt{Vehicle},x_j:\texttt{Pedestrian}.\ yield\_to(x_i,x_j).\\[3pt]
\textbf{Q30 }[\textsc{hard}]\textbf{: }&\text{``A pedestrian and a vehicle interact at the crosswalk without collision.''}\\
&\exists x_i:\texttt{Pedestrian},x_j:\texttt{Vehicle}.\ \Diamond_{[0,T]}(in\_crosswalk(x_i)\wedge near(x_i,x_j) \\
&\wedge \neg conflict\_proximity(x_i,x_j)).
\end{align*}

\paragraph{Difficulty by category and corpus.}
category~$\times$~difficulty~$\times$~corpus breakdown of the 300-intent benchmark, refining the
per-corpus totals of Table~\ref{tab:category_difficulty}.

\begin{table*}[h]
\centering\scriptsize
\setlength{\tabcolsep}{5pt}
\caption{Query category $\times$ difficulty $\times$ corpus for the full 300-intent benchmark.}
\label{tab:category_difficulty}
\begin{tabular}{l cccc cccc cccc}
\toprule
& \multicolumn{4}{c}{\textbf{LADDMS} (300)} & \multicolumn{4}{c}{\textbf{NGSIM} (86)}
& \multicolumn{4}{c}{\textbf{INTERACTION} (200)} \\
\cmidrule(lr){2-5} \cmidrule(lr){6-9} \cmidrule(lr){10-13}
Category & Easy & Med & Hard & All & Easy & Med & Hard & All & Easy & Med & Hard & All \\
\midrule
Unary motion         & 28 & 21 &  1 & 50 & 18 & 15 &  1 & 34 & 28 & 21 &  1 & 50 \\
Pairwise geometry    & 13 & 21 & 16 & 50 &  4 &  4 &  4 & 12 & 13 & 21 & 16 & 50 \\
Safety oriented      &  0 & 13 & 37 & 50 &  0 &  2 & 14 & 16 &  0 & 13 & 37 & 50 \\
Temporal composition &  1 & 28 & 21 & 50 &  1 & 16 &  7 & 24 &  1 & 28 & 21 & 50 \\
Map-aware zones      &  7 & 18 & 25 & 50 & --- & --- & --- & --- & --- & --- & --- & --- \\
Interaction macros   &  0 &  4 & 46 & 50 & --- & --- & --- & --- & --- & --- & --- & --- \\
\midrule
\textbf{Total} & \textbf{49} & \textbf{105} & \textbf{146} & \textbf{300}
               & \textbf{23} & \textbf{37} & \textbf{26} & \textbf{86}
               & \textbf{42} & \textbf{83} & \textbf{75} & \textbf{200} \\
\bottomrule
\end{tabular}
\end{table*}

\section{Retrieval Performance by Query Difficulty and Dataset}
\label{app:difficulty}

\begin{figure*}[h]
    \centering
    \includegraphics[width=.9\linewidth]{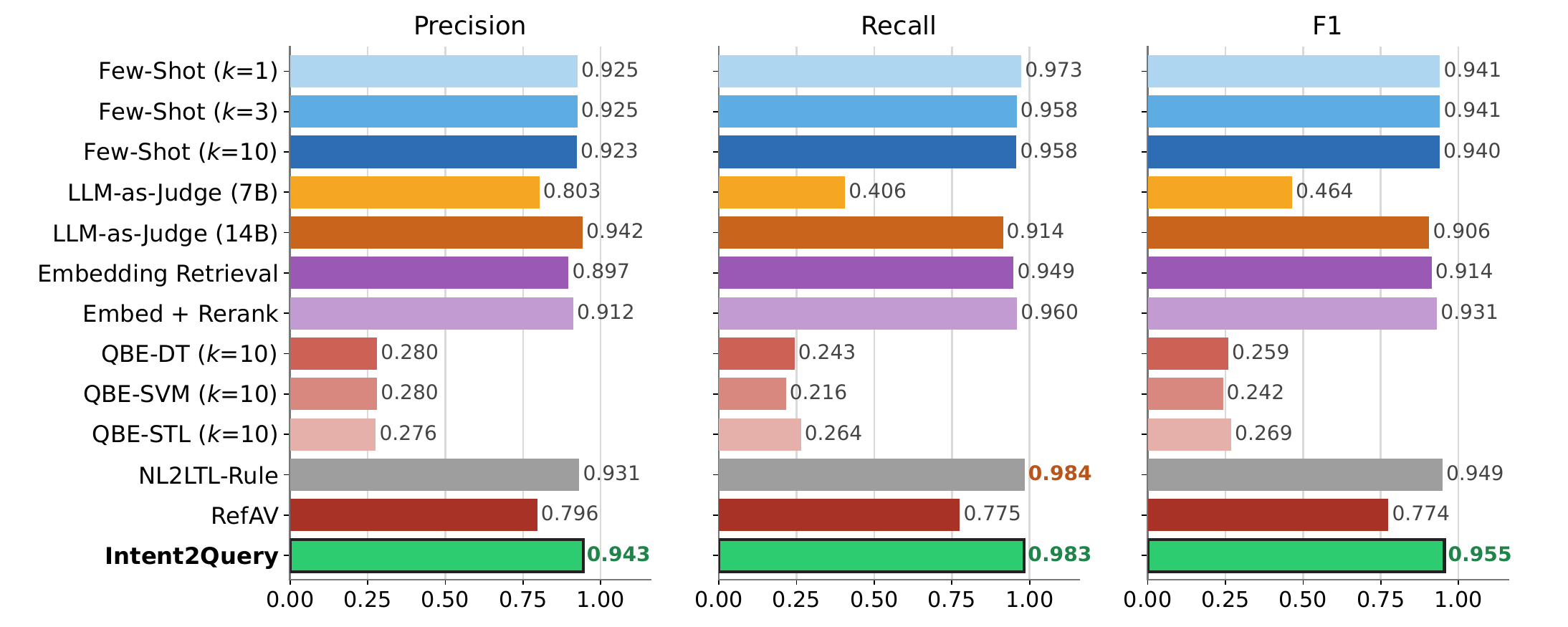}
    \caption{NGSIM: Precision, Recall and F1 on its 63 Medium and Hard queries for all twelve baselines and \inq{}.}
    \label{fig:medhard_ngsim}
\end{figure*}

\begin{figure*}[h]
    \centering
    \includegraphics[width=.9\linewidth]{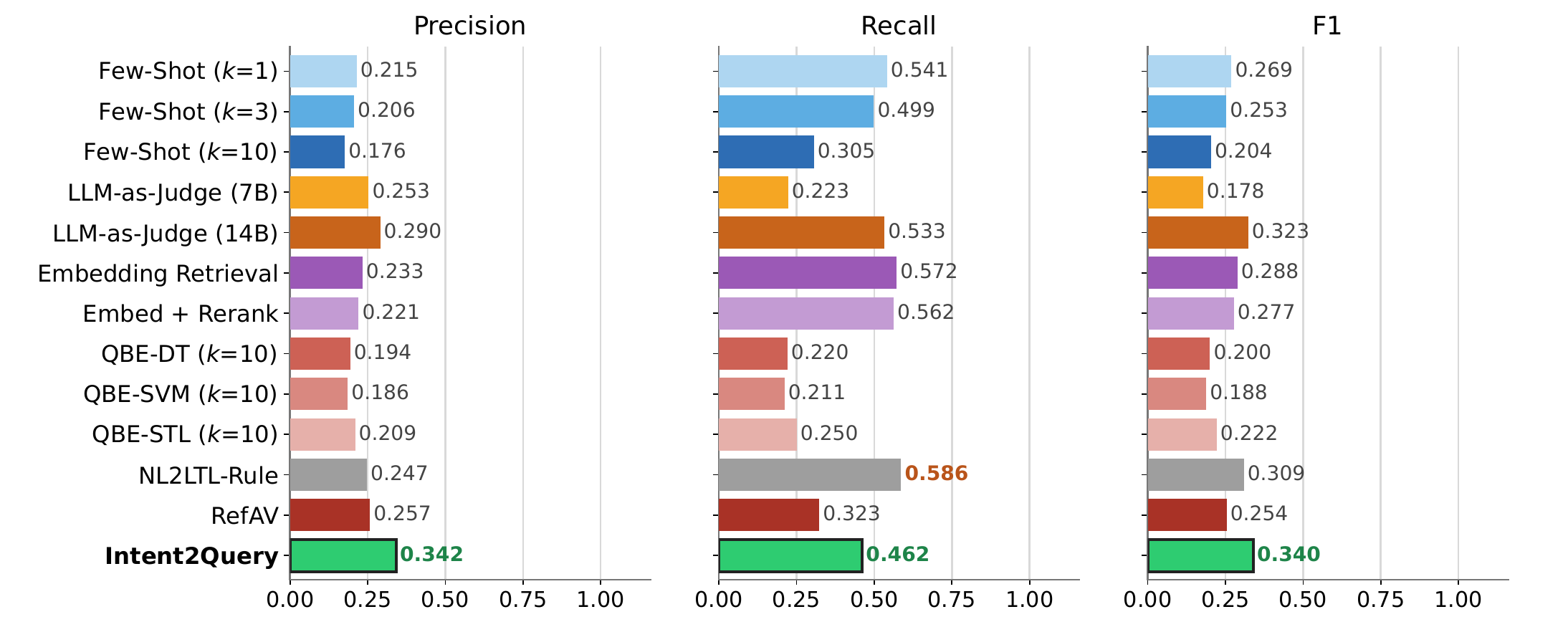}
    \caption{INTERACTION: Precision, Recall and F1 on its 158 Medium and Hard queries for all twelve baselines and \inq{}.}
    \label{fig:medhard_interaction}
\end{figure*}

Table~\ref{tab:difficulty_all} provides the full retrieval breakdown by method, dataset, and query difficulty, complementing the aggregate results in Tables~\ref{tab:retrieval_prf} and~\ref{tab:cross_dataset}. Table~\ref{tab:difficulty_sig} compares \inq{} against the strongest baseline in each dataset--difficulty cell using a paired bootstrap over queries ($B{=}10{,}000$, seed 42). 
\inq{} has the highest F1 point estimate in seven of the nine cells. In the other two cells, both Easy, RefAV is ahead by $0.018$ (LADDMS) and $0.025$ (INTERACTION), neither difference significant. 
Figures~\ref{fig:medhard_laddms}---\ref{fig:medhard_interaction} plot, for each dataset, the Precision, Recall and
F1 of all twelve baselines and \inq{} on its Medium and Hard queries. Together they show the precision/recall
trade-off that the aggregate F1 column of Table~\ref{tab:cross_dataset} compresses. \inq{} has the highest
Precision and the highest F1 on all three datasets. NL2LTL-Rule has the highest Recall on all three, which is a
consequence of untyped binding rather than a strength: it retrieves nearly every relevant scene together with a
large number of irrelevant ones, so on LADDMS its precision is less than half that of \inq{} ($0.287$ versus
$0.716$) and its F1 is correspondingly lower ($0.357$ versus $0.708$). Reading the three panels of each figure
together is the clearest statement of why F1, not Recall, is the appropriate headline metric for this task.

\begin{table*}[h]
\centering\scriptsize
\setlength{\tabcolsep}{3pt}
\caption{Retrieval performance by method, dataset, and query difficulty.}
\begin{tabular}{l ccc ccc ccc ccc}
\toprule
& \multicolumn{3}{c}{\textbf{Easy}} & \multicolumn{3}{c}{\textbf{Medium}}
& \multicolumn{3}{c}{\textbf{Hard}} & \multicolumn{3}{c}{\textbf{Overall}} \\
\cmidrule(lr){2-4} \cmidrule(lr){5-7} \cmidrule(lr){8-10} \cmidrule(lr){11-13}
Method & P & R & F1 & P & R & F1 & P & R & F1 & P & R & F1 \\
\midrule
\multicolumn{13}{l}{\textit{LADDMS} ($N_{\mathrm{easy}}{=}49$, $N_{\mathrm{med}}{=}105$, $N_{\mathrm{hard}}{=}146$)} \\
\midrule
Few-Shot ($k{=}1$) & 0.531 & 0.811 & 0.500 & 0.430 & 0.836 & 0.438 & 0.242 & 0.933 & 0.280 & 0.355 & 0.879 & 0.371 \\
Few-Shot ($k{=}3$) & 0.507 & 0.879 & 0.503 & 0.409 & 0.899 & 0.443 & 0.225 & 0.945 & 0.276 & 0.335 & 0.918 & 0.372 \\
Few-Shot ($k{=}10$) & 0.527 & 0.822 & 0.482 & 0.429 & 0.815 & 0.439 & 0.232 & 0.838 & 0.271 & 0.349 & 0.827 & 0.364 \\
LLM-as-Judge (7B) & 0.739 & 0.594 & 0.591 & 0.579 & 0.340 & 0.296 & 0.311 & 0.502 & 0.280 & 0.473 & 0.460 & 0.335 \\
LLM-as-Judge (14B) & 0.836 & 0.853 & 0.823 & \underline{0.696} & 0.797 & \underline{0.670} & 0.435 & 0.792 & 0.422 & 0.591 & 0.803 & \underline{0.573} \\
Embedding Retrieval & 0.558 & 0.724 & 0.570 & 0.451 & 0.800 & 0.502 & 0.230 & 0.763 & 0.288 & 0.361 & 0.769 & 0.409 \\
Embed\,+\,Rerank & 0.491 & 0.925 & 0.504 & 0.376 & 0.902 & 0.398 & 0.177 & \underline{0.962} & 0.223 & 0.298 & 0.935 & 0.330 \\
QBE-DT ($k{=}10$) & 0.593 & 0.775 & 0.614 & 0.570 & 0.796 & 0.599 & 0.331 & 0.721 & 0.376 & 0.457 & 0.756 & 0.493 \\
QBE-SVM ($k{=}10$) & 0.487 & 0.781 & 0.515 & 0.490 & 0.810 & 0.526 & 0.265 & 0.779 & 0.311 & 0.380 & 0.790 & 0.420 \\
QBE-STL ($k{=}10$) & 0.533 & 0.807 & 0.561 & 0.520 & 0.809 & 0.545 & 0.301 & 0.782 & 0.351 & 0.415 & 0.796 & 0.453 \\
NL2LTL-Rule & 0.539 & 0.896 & 0.582 & 0.413 & \underline{0.967} & 0.495 & 0.196 & 0.950 & 0.258 & 0.328 & \underline{0.947} & 0.394 \\
RefAV & \underline{0.934} & \underline{0.929} & \underline{0.910} & 0.666 & 0.619 & 0.589 & \underline{0.488} & 0.488 & \underline{0.439} & \underline{0.623} & 0.606 & 0.569 \\
\textbf{\inq{}} & \textbf{0.884} & \textbf{0.958} & \textbf{0.892} & \textbf{0.764} & \textbf{0.915} & \textbf{0.785} & \textbf{0.682} & \textbf{0.773} & \textbf{0.652} & \textbf{0.744} & \textbf{0.853} & \textbf{0.738} \\
\midrule
\multicolumn{13}{l}{\textit{NGSIM} ($N_{\mathrm{easy}}{=}23$, $N_{\mathrm{med}}{=}37$, $N_{\mathrm{hard}}{=}26$)} \\
\midrule
Few-Shot ($k{=}1$) & 0.933 & 0.992 & 0.951 & 0.909 & 0.964 & 0.922 & 0.949 & 0.987 & 0.967 & 0.927 & 0.978 & 0.943 \\
Few-Shot ($k{=}3$) & 0.932 & 0.990 & 0.949 & 0.908 & 0.936 & 0.922 & 0.948 & 0.990 & 0.968 & 0.927 & 0.967 & 0.943 \\
Few-Shot ($k{=}10$) & 0.929 & 0.992 & 0.947 & 0.907 & 0.935 & 0.920 & 0.947 & 0.989 & 0.967 & 0.925 & 0.967 & 0.941 \\
LLM-as-Judge (7B) & 0.866 & 0.574 & 0.615 & 0.846 & 0.341 & 0.420 & 0.742 & 0.499 & 0.527 & 0.820 & 0.451 & 0.504 \\
LLM-as-Judge (14B) & 0.989 & 0.912 & 0.930 & \underline{0.925} & 0.920 & 0.905 & \underline{0.965} & 0.906 & 0.908 & \underline{0.954} & 0.914 & 0.912 \\
Embedding Retrieval & 0.933 & 0.997 & 0.953 & 0.884 & 0.940 & 0.898 & 0.914 & 0.962 & 0.937 & 0.906 & 0.962 & 0.924 \\
Embed\,+\,Rerank & 0.934 & 0.999 & 0.955 & 0.910 & 0.959 & 0.927 & 0.914 & 0.961 & 0.936 & 0.918 & 0.970 & 0.937 \\
QBE-DT ($k{=}10$) & 0.129 & 0.123 & 0.126 & 0.214 & 0.182 & 0.196 & 0.375 & 0.331 & 0.349 & 0.240 & 0.211 & 0.223 \\
QBE-SVM ($k{=}10$) & 0.092 & 0.085 & 0.085 & 0.213 & 0.167 & 0.186 & 0.376 & 0.285 & 0.322 & 0.230 & 0.181 & 0.200 \\
QBE-STL ($k{=}10$) & 0.130 & 0.130 & 0.130 & 0.207 & 0.209 & 0.208 & 0.375 & 0.342 & 0.355 & 0.237 & 0.228 & 0.232 \\
NL2LTL-Rule & 0.936 & \underline{1.000} & 0.956 & 0.914 & \underline{0.972} & \underline{0.929} & 0.955 & \underline{1.000} & \underline{0.976} & 0.932 & \underline{0.988} & \underline{0.951} \\
RefAV & \underline{0.997} & 0.995 & \underline{0.996} & 0.742 & 0.723 & 0.715 & 0.872 & 0.850 & 0.859 & 0.850 & 0.834 & 0.834 \\
\textbf{\inq{}} & \textbf{0.996} & \textbf{0.996} & \textbf{0.996} & \textbf{0.921} & \textbf{0.972} & \textbf{0.933} & \textbf{0.974} & \textbf{0.998} & \textbf{0.985} & \textbf{0.957} & \textbf{0.986} & \textbf{0.966} \\
\midrule
\multicolumn{13}{l}{\textit{INTERACTION} ($N_{\mathrm{easy}}{=}42$, $N_{\mathrm{med}}{=}83$, $N_{\mathrm{hard}}{=}75$)} \\
\midrule
Few-Shot ($k{=}1$) & 0.421 & 0.724 & 0.494 & 0.267 & 0.625 & 0.330 & 0.156 & 0.448 & 0.203 & 0.258 & 0.580 & 0.316 \\
Few-Shot ($k{=}3$) & 0.415 & 0.685 & 0.477 & 0.257 & 0.572 & 0.310 & 0.150 & 0.417 & 0.189 & 0.250 & 0.538 & 0.300 \\
Few-Shot ($k{=}10$) & 0.386 & 0.606 & 0.425 & 0.226 & 0.367 & 0.260 & 0.120 & 0.237 & 0.141 & 0.220 & 0.369 & 0.250 \\
LLM-as-Judge (7B) & 0.560 & 0.446 & 0.443 & 0.350 & 0.256 & 0.230 & 0.146 & 0.186 & 0.121 & 0.317 & 0.269 & 0.234 \\
LLM-as-Judge (14B) & 0.558 & 0.681 & 0.583 & \underline{0.364} & 0.618 & \underline{0.403} & 0.208 & 0.438 & 0.235 & \underline{0.346} & 0.564 & \underline{0.377} \\
Embedding Retrieval & 0.456 & 0.698 & 0.502 & 0.294 & 0.650 & 0.357 & 0.166 & 0.485 & 0.213 & 0.280 & 0.598 & 0.333 \\
Embed\,+\,Rerank & 0.445 & 0.717 & 0.503 & 0.265 & 0.627 & 0.330 & 0.171 & 0.491 & 0.219 & 0.268 & 0.595 & 0.325 \\
QBE-DT ($k{=}10$) & 0.387 & 0.389 & 0.381 & 0.237 & 0.260 & 0.242 & 0.145 & 0.177 & 0.154 & 0.234 & 0.256 & 0.238 \\
QBE-SVM ($k{=}10$) & 0.316 & 0.351 & 0.316 & 0.233 & 0.250 & 0.231 & 0.134 & 0.168 & 0.141 & 0.213 & 0.240 & 0.215 \\
QBE-STL ($k{=}10$) & 0.399 & 0.434 & 0.410 & 0.258 & 0.293 & 0.267 & 0.156 & 0.204 & 0.171 & 0.249 & 0.289 & 0.261 \\
NL2LTL-Rule & 0.480 & \underline{0.736} & 0.546 & 0.307 & \underline{0.660} & 0.376 & 0.181 & \underline{0.505} & \underline{0.235} & 0.296 & \underline{0.618} & 0.359 \\
RefAV & \underline{0.593} & 0.688 & \underline{0.613} & 0.287 & 0.374 & 0.287 & \underline{0.224} & 0.267 & 0.217 & 0.327 & 0.400 & 0.329 \\
\textbf{\inq{}} & \textbf{0.655} & \textbf{0.612} & \textbf{0.588} & \textbf{0.408} & \textbf{0.571} & \textbf{0.424} & \textbf{0.269} & \textbf{0.340} & \textbf{0.247} & \textbf{0.408} & \textbf{0.493} & \textbf{0.392} \\
\bottomrule
\end{tabular}
\label{tab:difficulty_all}
\end{table*}

\begin{table}[h]
\centering\scriptsize
\setlength{\tabcolsep}{4pt}
\caption{Paired bootstrap comparison of \inq{} against the strongest baseline.}
\label{tab:difficulty_sig}
\begin{tabular}{ll r c l r c c}
\toprule
Dataset & Difficulty & $N$ & \inq{} F1 & Best baseline & $\Delta$F1 & 95\% CI \\
\midrule
LADDMS & Easy & 49 & 0.892 & RefAV (0.910) & -0.018 & [-0.063, +0.038] \\
 & Medium & 105 & 0.785 & LLM-as-Judge (14B) (0.670) & +0.115 & [+0.046, +0.209]  \\
 & Hard & 146 & 0.652 & RefAV (0.439) & +0.213 & [+0.141, +0.283]  \\
\midrule
NGSIM & Easy & 23 & 0.996 & RefAV (0.996) & +0.000 & [-0.002, +0.002]  \\
 & Medium & 37 & 0.933 & NL2LTL-Rule (0.929) & +0.004 & [+0.002, +0.006]  \\
 & Hard & 26 & 0.985 & NL2LTL-Rule (0.976) & +0.009 & [+0.004, +0.015]  \\
\midrule
INTERACTION & Easy & 42 & 0.588 & RefAV (0.613) & -0.025 & [-0.101, +0.056]  \\
 & Medium & 83 & 0.424 & LLM-as-Judge (14B) (0.403) & +0.021 & [-0.007, +0.048]  \\
 & Hard & 75 & 0.247 & NL2LTL-Rule (0.235) & +0.011 & [-0.025, +0.051]  \\
\bottomrule
\end{tabular}
\end{table}

\section{Ablation Studies}
\label{app:exp_ablation}

\paragraph{Ablation setting.}
To quantify the contribution of each DSL component and executor design, we perform controlled
ablations on the \inq{} system, removing or simplifying one component at a time: interaction
event macros, map-aware predicates, pairwise geometric predicates, temporal operators, typed
bindings, and quantitative ranking. We also compare full robustness-based ranking against
Boolean-only matching.

\begin{table*}[h]
\centering\scriptsize
\setlength{\tabcolsep}{5pt}
\renewcommand{\arraystretch}{1.1}
\caption{Component ablation over full queries on LADDMS.}
\label{tab:ablation}
\begin{tabular}{l ccc c c cc}
\toprule
Configuration & P & R & F1 & $\Delta$F1 & 95\% CI (F1) & nDCG@10 & $\Delta$nDCG \\
\midrule
\textbf{Full (\inq{})} & \textbf{0.744} & 0.853 & \textbf{0.738} & --- & [0.705, 0.768] & \textbf{0.787} & --- \\
\midrule
No types & 0.352 & \textbf{0.942} & 0.413 & \textbf{$-$0.325} & [0.371, 0.456] & 0.429 & \textbf{$-$0.359} \\
No map & 0.592 & 0.921 & 0.627 & \textbf{$-$0.111} & [0.590, 0.664] & 0.685 & \textbf{$-$0.103} \\
No pairwise & 0.646 & 0.911 & 0.695 & \textbf{$-$0.043} & [0.661, 0.727] & 0.723 & \textbf{$-$0.065} \\
No temporal & 0.695 & 0.787 & 0.680 & \textbf{$-$0.057} & [0.643, 0.717] & 0.779 & \textbf{$-$0.008} \\
No macros & 0.639 & 0.935 & 0.684 & \textbf{$-$0.054} & [0.651, 0.717] & 0.693 & \textbf{$-$0.095} \\
\midrule
Boolean-only & \textbf{0.744} & 0.853 & \textbf{0.738} & $\phantom{-}$0.000 & [0.705, 0.768] & 0.737 & \textbf{$-$0.050} \\
No ranking & \textbf{0.744} & 0.853 & \textbf{0.738} & $\phantom{-}$0.000 & [0.705, 0.768] & 0.737 & \textbf{$-$0.050} \\
\bottomrule
\end{tabular}
\end{table*}

\begin{figure*}[h]
    \centering
    \includegraphics[width=.9\linewidth]{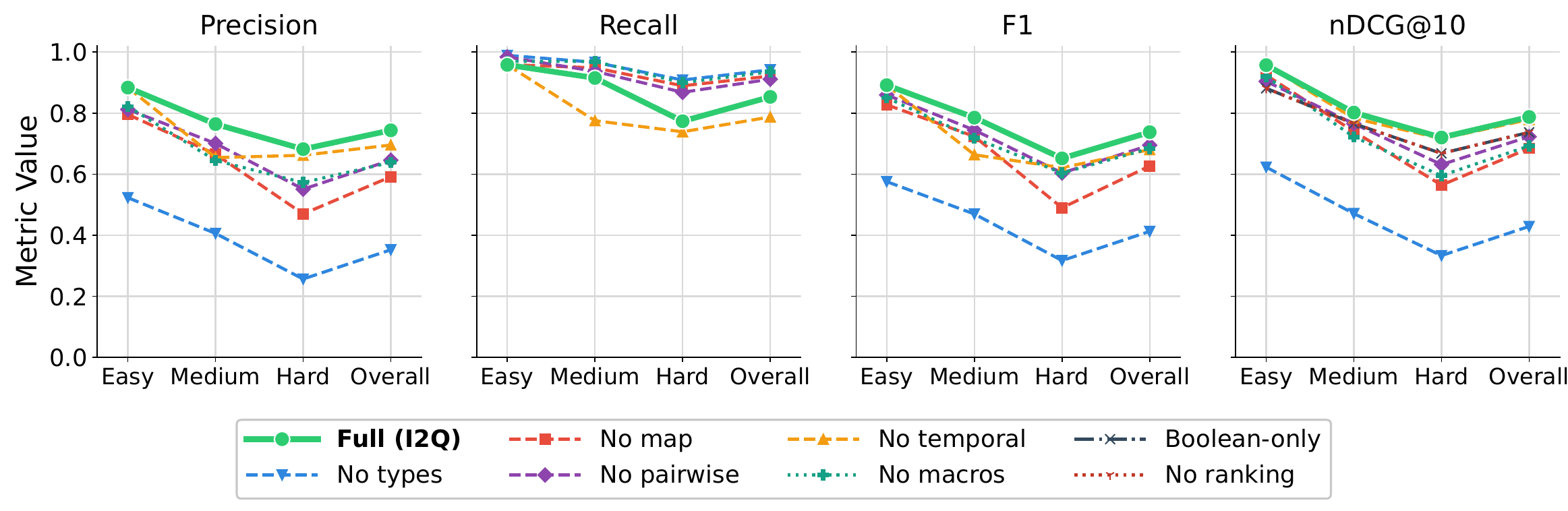}
    \caption{Impact of removing each DSL component, across difficulty levels on full queries.}
    \label{fig:ablation}
\end{figure*}

\paragraph{Result discussion.}
Table~\ref{tab:ablation} and Figure~\ref{fig:ablation} show that the DSL components contribute along three complementary dimensions: retrieval accuracy, compositional expressiveness, and ranking/auditability.

\textit{Retrieval-critical: typed bindings and map grounding.}
Typed bindings and map predicates provide the largest retrieval gains, validating the need for domain-specific semantics beyond generic formal execution. Removing type constraints causes the largest drop in both F1 and nDCG@10, mainly through over-retrieval: without explicit types, a query such as ``a pedestrian crosses'' can also bind vehicles or cyclists. Removing map predicates similarly harms queries involving regions such as crosswalks and stop bars. These results show that typed entities and map grounding are essential for precise scene retrieval.

\textit{Expressiveness: relational and temporal composition.}
Pairwise geometry and temporal operators enable compositional queries involving multi-agent relations and event timing. Removing either lowers F1 significantly ($-0.043$ and $-0.057$). Pairwise predicates also shape the ranking (nDCG@10 $-0.065$), whereas temporal operators barely do ($-0.008$). 

\textit{Ranking and explainability: quantitative robustness and macros.}
Quantitative STL robustness primarily improves ranking rather than set retrieval. Replacing it with Boolean matching leaves F1 unchanged because the same scenes are retrieved, but lowers nDCG@10 by $0.050$ by removing continuous match-strength information. Removing the macro layer, which turns each event macro into an always-true atom as the map and pairwise ablations do for their predicates, lowers F1 by $0.054$ and nDCG@10 by $0.095$, because events such as hard braking are no longer checked. Macros also make generated queries concise, human-readable, and auditable; for example, \texttt{hard\_brake(v)} is easier to verify than its expanded kinematic and temporal constraints.

\textit{Higher recall without a component is over-retrieval.}
Removing types or map, pairwise, or macro conditions relaxes the query: a removed condition becomes an always-true atom, and without types a variable can bind any agent. These configurations therefore match more scenes (on average 336--627 per query instead of 289), so recall rises (to 0.911--0.942) while precision falls (to 0.352--0.646) and F1 drops; No temporal instead lowers recall, because its conditions must then hold at the same instant. This trade-off favors the full configuration for its intended use: driving corpora are large and most intents describe common behaviors with many matching scenes (a median of 61 per LADDMS query), so the goal is a precise result set with the most relevant scenes ranked first, not every occurrence in the corpus. Recall matters more for rare, safety-critical edge cases, and \inq{} can favor it there without retraining: on the 15 LADDMS safety intents with at most 20 relevant scenes (median 7), relaxing the match threshold from $\rho > 0$ to $\rho > -2$ raises recall from $0.846$ to $0.985$, while the result set grows only from 9 to 26 scenes per query (precision falls from $0.768$ to $0.336$).

\section{Runtime and Scalability}
\label{app:runtime}

We measure runtime on a workstation CPU (AMD Threadripper PRO 7975WX), using a single thread. The machine also
has an NVIDIA RTX 6000 Ada GPU. 
We run all 300 LADDMS intents over the 940-scene corpus. Table~\ref{tab:runtime} reports the results.

\begin{table}[h]\centering\scriptsize
\caption{Runtime of \inq{}.}
\label{tab:runtime}
\begin{tabular}{llr}
\toprule
Stage & Component & Time \\
\midrule
\multicolumn{3}{l}{\textit{One-time startup}} \\
& Load 940-scene corpus from cache & 0.8\,s \\
\midrule
\multicolumn{3}{l}{\textit{Parsing (per query)}} \\
& Qwen2.5-7B, unconstrained (mean) & 0.96\,s \\
\midrule
\multicolumn{3}{l}{\textit{STL evaluation (per query, 940 scenes)}} \\
& Median & 2.0\,s \\
& Mean & 10.4\,s \\
& 95th percentile & 37.9\,s \\
& Single-agent intents, mean ($n{=}126$) & 2.2\,s \\
& Two-agent intents, mean ($n{=}164$) & 15.3\,s \\
\midrule
\multicolumn{3}{l}{\textit{End-to-end}} \\
& One query & 11.4\,s \\
& 300 queries $\times$ 940 scenes & 57\,min (0.95\,h) \\
\bottomrule
\end{tabular}
\end{table}

\paragraph{Scaling.} Evaluation is independent across scenes and intents, so it parallelizes across cores and
machines without coordination; Table~\ref{tab:runtime} uses one thread of a 32-core CPU. The cost is linear in
the number of scenes.
For a corpus of one million LADDMS-like scenes, linear extrapolation yields approximately 1 minute on a modern 192-core server CPU, assuming ideal scene-level parallelism. These estimates are theoretical rather than measured at scale; actual latency depends on parallel efficiency and hardware characteristics. Further acceleration is possible through candidate pruning by agent type and map zone, or GPU-accelerated execution. Intent2Query therefore targets scalable batch corpus mining and retrieval over pre-filtered candidates, with interactive retrieval remaining a potential direction for optimized implementations.

\paragraph{Frontier LLM judge.} The Claude Opus 5.5 judge of Tables~\ref{tab:retrieval_prf} and~\ref{tab:ranking_quality} makes one API call for every pair of query and scene, 940 calls per query. Judging the 30 expert-written queries Q01--Q30 took 136 minutes with four concurrent requests, about 270\,s per query, and cost \$51.43, or \$1.71 per query, computed at list prices from the token usage the API reports; each scene caption was cached once and reused across the 30 queries. A query issued on its own cannot reuse cached captions, and we estimate that it would cost about \$10.5 at list prices. Like that of \inq{}, the judge's cost grows linearly with the number of scenes, but every scene is a paid API call, and its throughput is bounded by the provider's rate limits rather than by local cores.

\section{Human-in-the-loop Annotation Tool}
\label{app:annotation_tool}

\begin{figure}[h]
    \centering
    \includegraphics[width=\linewidth]{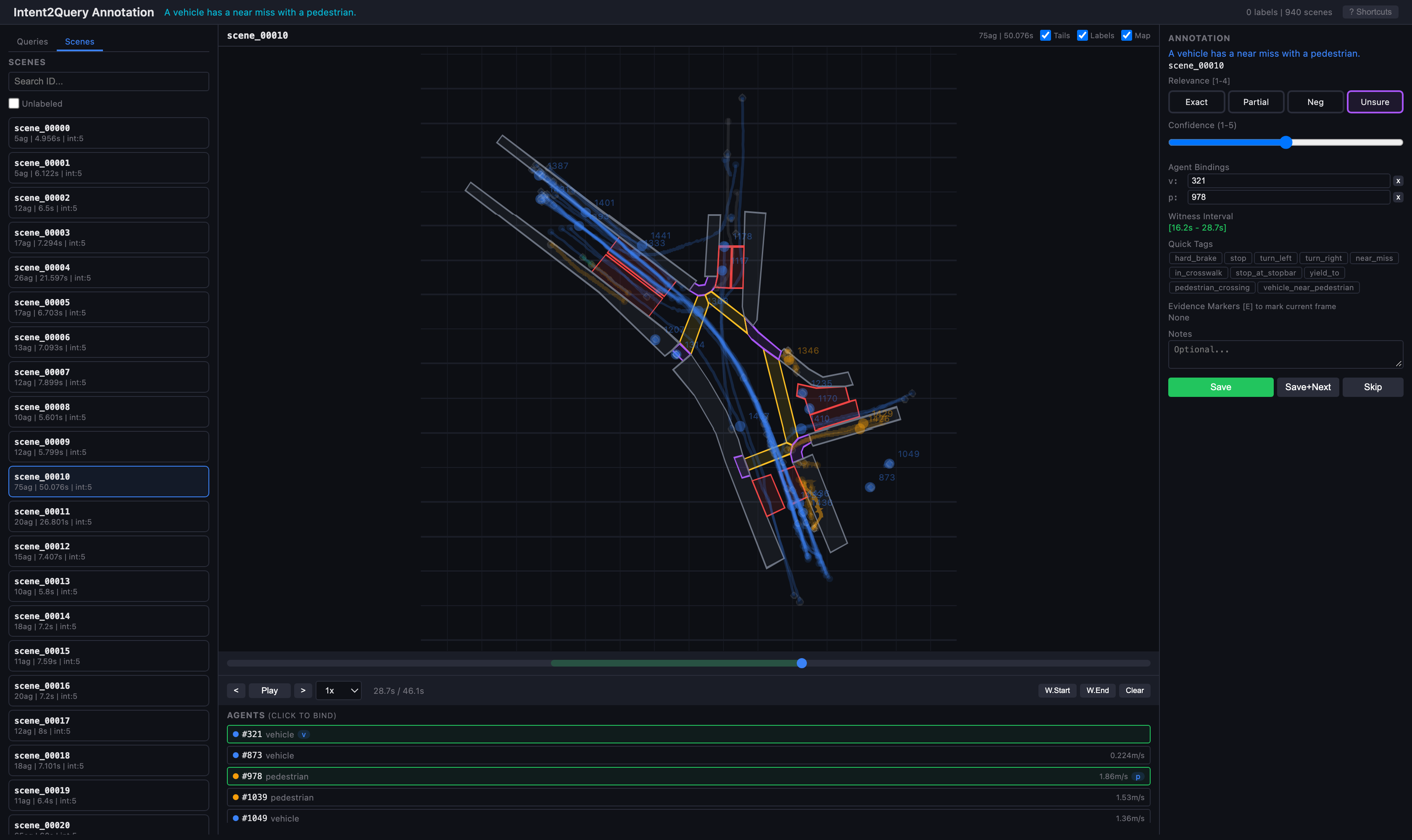}
    \caption{Human-in-the-loop annotation interface.}
    \label{fig:annotation_tool}
\end{figure}

Figure~\ref{fig:annotation_tool} shows the interface used for expert verification of
query--scene relevance labels. The tool visualizes the trajectories of multiple agents in each
scene and presents the corresponding query to the annotator, who assigns one of four relevance
levels: exact, partial, negative, or unsure. Annotators may also provide optional witness
annotations, including the relevant agent bindings and temporal intervals. These annotations are
used to construct the graded relevance ground truth for the LADDMS ranking evaluation.

\setcounter{section}{7}

\newtcolorbox{llmprompt}[1][]{enhanced, breakable, colback=gray!6, colframe=black!65, colbacktitle=black!75,
  coltitle=white, fonttitle=\bfseries\small\sffamily, fontupper=\tiny\ttfamily, boxrule=0.8pt, arc=3pt,
  left=8pt, right=8pt, top=6pt, bottom=6pt, title={#1}}
\newcommand{\placeholder}[1]{\textcolor{blue!70!black}{\textbf{\{#1\}}}}
\newcommand{\promptnote}[1]{{\normalfont\itshape\color{black!55}#1}}

\section{Baselines: Implementations and Configurations}
\label{app:baselines}

This appendix specifies the 12 baselines of Tables~\ref{tab:retrieval_prf}--\ref{tab:ranking_quality},
\ref{tab:difficulty_all} and~\ref{tab:difficulty_sig} (Table~\ref{tab:baselines}) and the further text models we
evaluated: their inputs, models and settings, label use and decision rules. %

\begin{table}[h]
\centering\scriptsize
\setlength{\tabcolsep}{3pt}
\caption{The 12 baselines settings.}
\label{tab:baselines}
\begin{tabular}{>{\raggedright\arraybackslash}p{2.3cm} >{\raggedright\arraybackslash}p{2.0cm} >{\raggedright\arraybackslash}p{4.4cm} >{\raggedright\arraybackslash}p{1.9cm} >{\raggedright\arraybackslash}p{2.1cm}}
\toprule
Baseline & Reads & Model or learner & Labeled scenes & Retrieves a scene if \\
\midrule
Few-Shot ($k = 1, 3, 10$) & 26 scene features & cosine similarity to the mean of $k$ example scenes & $k$ relevant & score $\geq$ cutoff \\
LLM-as-Judge (7B, 14B) & full caption, intent & Qwen2.5-7B- or 14B-Instruct (4-bit), one call per (intent, scene) & none & $p_{\text{yes}} > 0.5$ \\
Embedding Retrieval & compact caption, intent & all-MiniLM-L6-v2, cosine similarity & none & score $\geq$ cutoff \\
Embed + Rerank & full caption, intent & ms-marco-MiniLM-L-6-v2 cross-encoder on every scene & none & score $\geq$ cutoff \\
QBE-DT & 26 scene features & decision tree, depth 5 & 10 relevant, 10 other & classified relevant \\
QBE-SVM & 26 scene features & SVM, RBF kernel, $C = 1$ & 10 relevant, 10 other & classified relevant \\
QBE-STL & 12 scene signals & best of 15 single-signal STL templates & 10 relevant, 10 other & template satisfied \\
NL2LTL-Rule & intent, tracks & 22 pattern rules to LTL, Boolean evaluation & none & formula true \\
RefAV & intent, tracks & Qwen2.5-7B writes a Python program over 19 functions (Section~\ref{app:bl_prog}) & none & program outputs an object \\
\bottomrule
\end{tabular}
\end{table}

\raggedbottom

\subsection{Common protocol}
\label{app:bl_protocol}

\paragraph{Data and metrics.} Every baseline uses the same scenes, reference labels and metrics as \inq{}: $P$, $R$
and $F_1$ per intent, averaged over intents, with differences tested by a paired bootstrap over intents. Ranking measures use each baseline's score.

\paragraph{Cutoffs.} Few-Shot, the embedders and the reranker give every scene a similarity score, so they
need a cutoff, a minimum score, to return a set of scenes. The cutoff never uses the labels of the intent being
evaluated: the intents are split into two folds, with paraphrases of one query in the same fold, and each fold
uses the cutoff that gives the highest $F_1$ on the other fold.\footnote{Folds from scikit-learn's
\texttt{StratifiedGroupKFold} (seed 42), stratified by difficulty and grouped by the gold program's predicates,
operators and agent types; the candidate cutoffs are 50 evenly spaced percentiles (1st to 99th) of the other
fold's scores; NGSIM and INTERACTION intents keep the fold of their LADDMS counterpart.} \inq{} needs no cutoff:
it returns every scene whose robustness is above zero.

\paragraph{Labeled examples.} Few-Shot ($k$) receives $k$ relevant scenes of the evaluated intent, and QBE methods use 10
relevant and 10 non-relevant ones, drawn five times (seeds 42--46); examples are excluded from scoring, and results
are averaged over the draws. 

\subsection{Scene inputs}
\label{app:bl_repr}

\paragraph{Features.} Few-Shot, QBE-DT and QBE-SVM describe a scene by 26 statistics, z-scored over the corpus: agent
counts and duration; statistics of speed, acceleration and net heading change, with indicators for stopping
($\leq 0.5$ m/s), hard braking ($\leq -2.5$ m/s$^2$) and turning (more than $25^\circ$); and the minimum and mean
pairwise distance, the largest closing speed, a time-to-collision proxy, and whether a pedestrian and a vehicle come
within 5 m. QBE-STL uses the 12 scene-level signals of Table~\ref{tab:qbe_stl}.

\paragraph{Captions.} The \emph{full caption} (example of LADDMS scene 00012 is shown below), read by every text baseline except Embedding
Retrieval, lists the agent counts and duration, 10 closest agent pairs and every agent's speed, stops, acceleration, braking, turn, speed changes and zone
intervals. 

\begin{llmprompt}[Full caption of LADDMS scene 00012 (abbreviated: 4 of its 10 pairs and 3 of its 15 agents)]
\begin{alltt}
Scene with 14 vehicles, 1 pedestrian, 0 cyclists; duration 7.4 s.
Closest pairs:
- Vehicle 2080 and Vehicle 2084: distance 1.9-2.5 m; closest at t=2.2 s; very close encounter (under 3
    m); max closing speed 1.1 m/s; min time-to-collision 1.9 s.
...
- Vehicle 1314 and Pedestrian 2030: distance 3.2-3.3 m; closest at t=3.4 s; close encounter (under 5
    m).
...
Agents:
- Vehicle 1314; speed 0.0-0.1 m/s; stops; acceleration -1.0 to 1.4 m/s^2; travels straight; in
    pedestrian waiting area from t=0.2 s to t=0.3 s.
...
- Pedestrian 2030; speed 0.0-0.5 m/s; stops; acceleration -1.0 to 0.0 m/s^2; turns left about 27
    degrees; in crosswalk from t=0.0 s to t=3.4 s.
...
- Vehicle 2080; speed 2.4-7.7 m/s; decelerates from 7.7 to 2.4 m/s; acceleration -11.3 to 2.7 m/s^2;
    hard braking; strong acceleration; travels straight; in stop bar from t=1.2 s to t=3.4 s.
...
\end{alltt}
\end{llmprompt}

\subsection{Few-Shot and query by example}
\label{app:bl_qbe}

Few-Shot scores every scene by the cosine similarity between its features and the mean of the $k$ examples'
features ($k = 1$, 3 and 10). QBE fits a classifier on its 20 examples, with the features standardized on them:
QBE-DT is scikit-learn's \texttt{DecisionTreeClassifier} (\texttt{max\_depth=5}), QBE-SVM is \texttt{SVC} (RBF
kernel, $C = 1$, \texttt{gamma="scale"}), and QBE-STL keeps the template and threshold of Table~\ref{tab:qbe_stl}
with the highest $F_1$ on the examples. QBE retrieves the scenes it classifies as relevant, with no cutoff, and ranks
by the tree's class probability, the SVM's decision value or the signed margin to the STL threshold. 

\begin{table}[h]
\centering\scriptsize
\setlength{\tabcolsep}{4pt}
\caption{QBE-STL templates.}
\label{tab:qbe_stl}
\begin{tabular}{l l l}
\toprule
Template & Signal & Threshold grid for $\theta$ \\
\midrule
$\mathbf{F}_{[0,T]}\,(\mathit{speed}(x) < \theta)$ & min. speed & 0.1, 0.3, 0.5, 1, 1.5, 2, 3 m/s \\
$\mathbf{F}_{[0,T]}\,(\mathit{speed}(x) > \theta)$ & max. speed & 5, 8, 10, 12, 15, 18, 20, 25 m/s \\
$\mathbf{G}_{[0,T]}\,(\mathit{speed}(x) \geq \theta)$ & min. speed & 0.5, 1, 1.5, 2, 3, 5 m/s \\
$\mathbf{F}_{[0,T]}\,(\mathit{accel}(x) \leq \theta)$ & min. acceleration & $-$8, $-$6, $-$4.5, $-$3.5, $-$2.5, $-$2, $-$1.5, $-$1 m/s$^2$ \\
$\mathbf{F}_{[0,T]}\,(\mathit{accel}(x) \geq \theta)$ & max. acceleration & 1, 1.5, 2, 2.5, 3.5, 4.5, 6 m/s$^2$ \\
$\mathbf{F}_{[0,T]}\,(\Delta\mathit{heading}(x) > \theta)$ & max. net heading change & 10, 15, 20, 25, 35, 45, 60, 90$^\circ$ \\
$\mathbf{G}_{[0,T]}\,(\Delta\mathit{heading}(x) < \theta)$ & max. net heading change & 5, 10, 15, 20, 25$^\circ$ \\
$\mathbf{F}_{[0,T]}\,(\mathit{distance}(x, y) \leq \theta)$ & min. pairwise distance & 1, 2, 3, 5, 7, 10, 15, 20 m \\
$\mathbf{G}_{[0,T]}\,(\mathit{distance}(x, y) > \theta)$ & min. pairwise distance & 3, 5, 10, 15, 20, 30 m \\
$\mathbf{F}_{[0,T]}\,(\mathit{distance}(p, v) < \theta)$ & min. pedestrian--vehicle distance & 2, 3, 5, 7, 10, 15 m \\
$\mathbf{F}_{[0,T]}\,(\mathit{closing\_speed}(x, y) > \theta)$ & max. closing speed & 2, 5, 8, 10, 15, 20 m/s \\
$\mathbf{F}_{[0,T]}\,(|\Delta\mathit{speed}(x)| > \theta)$ & max. speed change & 2, 3, 5, 7, 10, 15 m/s \\
$\#\mathit{agents} \geq \theta$ & number of agents & 3, 5, 8, 10, 15, 20 \\
$\#\mathit{pedestrians} \geq \theta$ & number of pedestrians & 1, 2, 3, 5 \\
\bottomrule
\end{tabular}
\end{table}

\subsection{Embedders, rerankers and fine-tuning}
\label{app:bl_text}

All text models run with sentence-transformers (Table~\ref{tab:text_models}). A bi-encoder embeds the intent, with
the model's query template, and the caption, and scores their cosine similarity; a cross-encoder scores
the intent with the caption of every scene, with no first-stage retrieval. 
Besides the baseline comparison table rows (Embedding Retrieval, Embed + Rerank), we evaluated four further zero-shot embedders, a
stronger reranker (bge-reranker-v2-m3
and a fine-tuned bge-large-en-v1.5. Table~\ref{tab:text_results} gives their results.

\begin{table}[h]
\centering\scriptsize
\setlength{\tabcolsep}{4pt}
\caption{Text models (Hugging Face identifiers). Window: maximum input length in tokens. Passages: mean number per
LADDMS scene.}
\label{tab:text_models}
\begin{tabular}{l l l c c}
\toprule
Model & Role & Caption & Window & Passages \\
\midrule
\texttt{sentence-transformers/all-MiniLM-L6-v2} & Embedding Retrieval & compact, truncated & 256 & 1 \\
\texttt{sentence-transformers/all-MiniLM-L6-v2} & further embedder & full & 256 & 8.9 \\
\texttt{BAAI/bge-large-en-v1.5} & further embedder & full & 512 & 4.1 \\
\texttt{intfloat/e5-large-v2} & further embedder & full & 512 & 4.1 \\
\texttt{BAAI/bge-m3} (dense) & further embedder & full & 1024 & 2.0 \\
\texttt{Qwen/Qwen3-Embedding-0.6B} (16-bit) & further embedder & full & 1024 & 2.4 \\
\texttt{cross-encoder/ms-marco-MiniLM-L-6-v2} & Embed + Rerank & full & 512 & 4.2 \\
\texttt{BAAI/bge-reranker-v2-m3} & further reranker & full & 1024 & 2.1 \\
\texttt{BAAI/bge-large-en-v1.5}, fine-tuned & fine-tuned embedder & full & 512 & 4.1 \\
\bottomrule
\end{tabular}
\end{table}

\begin{table}[h]
\centering\scriptsize
\setlength{\tabcolsep}{2.5pt}
\caption{Retrieval performance across different text models.}
\label{tab:text_results}
\vspace{3pt}
\begin{tabular}{>{\raggedright\arraybackslash}p{4cm} c c c c c c}
\toprule
& \multicolumn{2}{c}{LADDMS} & \multicolumn{2}{c}{NGSIM} & \multicolumn{2}{c}{INTERACTION} \\
\cmidrule(lr){2-3}\cmidrule(lr){4-5}\cmidrule(lr){6-7}
Model & $F_1$ & $\Delta F_1$ [95\% CI] & $F_1$ & $\Delta F_1$ [95\% CI] & $F_1$ & $\Delta F_1$ [95\% CI] \\
\midrule
\multicolumn{7}{l}{\textit{Zero-shot bi-encoders}} \\
all-MiniLM-L6-v2, compact caption (Embedding Retrieval) & 0.409 & +0.329 [0.292, 0.364] & 0.924 & +0.041 [0.012, 0.079] & 0.333 & +0.058 [0.030, 0.087] \\
all-MiniLM-L6-v2, full caption & 0.375 & +0.363 [0.325, 0.400] & 0.932 & +0.033 [0.011, 0.065] & 0.328 & +0.064 [0.033, 0.094] \\
bge-large-en-v1.5 & 0.421 & +0.316 [0.278, 0.355] & 0.896 & +0.070 [0.027, 0.121] & 0.319 & +0.072 [0.043, 0.102] \\
e5-large-v2 & 0.347 & +0.391 [0.353, 0.428] & 0.933 & +0.033 [0.012, 0.063] & 0.324 & +0.068 [0.039, 0.096] \\
bge-m3 & 0.353 & +0.385 [0.346, 0.424] & 0.910 & +0.056 [0.021, 0.100] & 0.319 & +0.073 [0.044, 0.103] \\
Qwen3-Embedding-0.6B & 0.395 & +0.342 [0.305, 0.379] & 0.915 & +0.050 [0.025, 0.080] & 0.333 & +0.059 [0.032, 0.086] \\
\midrule
\multicolumn{7}{l}{\textit{Zero-shot cross-encoders}} \\
ms-marco-MiniLM-L-6-v2 (Embed\,+\,Rerank) & 0.330 & +0.407 [0.368, 0.446] & 0.937 & +0.028 [0.008, 0.059] & 0.325 & +0.067 [0.038, 0.096] \\
bge-reranker-v2-m3 & 0.296 & +0.429 [0.361, 0.498] & 0.937 & +0.028 [0.007, 0.059] & 0.332 & +0.059 [0.032, 0.088] \\
\midrule
\multicolumn{7}{l}{\textit{Fine-tuned on labels}} \\
bge-large-en-v1.5, fine-tuned on each set & 0.501 & +0.236 [0.203, 0.269] & 0.947 & +0.018 [0.008, 0.034] & 0.365 & +0.027 [0.000, 0.054] \\
\quad transfer: fine-tuned on LADDMS & -- & -- & 0.795 & +0.171 [0.110, 0.238] & 0.249 & +0.143 [0.104, 0.183] \\
\midrule
\inq{} & 0.738 & -- & 0.966 & -- & 0.392 & -- \\
\bottomrule
\end{tabular}
\par\smallskip
\end{table}

\paragraph{Results.} Larger zero-shot embedders and a stronger reranker do not change the comparison
(Table~\ref{tab:text_results}): none improves on Embedding Retrieval or Embed\,+\,Rerank by more than 0.012 $F_1$
on any dataset, and every one remains significantly below \inq{} on all three datasets. Fine-tuning
bge-large-en-v1.5 on the other fold's labels gives the strongest text baseline, yet \inq{}, which uses no labels, is
still significantly better on all three datasets.

\subsection{LLM-as-Judge}
\label{app:bl_llm}

\paragraph{LLM-as-Judge.} For each (intent, scene) pair, Qwen2.5-7B- or 14B-Instruct receives the instruction, the scene's full caption and the intent; from its next-token distribution we take $p_{\text{yes}}$, the probability of answering yes rather than no, retrieve the scene if $p_{\text{yes}} > 0.5$, and rank scenes by $p_{\text{yes}}$.

\paragraph{Frontier LLM judge (Claude Opus 5.5).} On the 30 expert-written queries Q01--Q30, we also run Claude
Opus 5.5 (\texttt{claude-opus-5-5}, Anthropic API, December 2026) as a judge over all 940 LADDMS scenes, one call per
(intent, scene) pair, 28{,}200 judgments in all. It reads the same full caption and intent in the same prompt layout
as the Qwen judges. Because the API returns no token probabilities, the instruction's last sentence, ``Answer ONLY
\textquotesingle{}yes\textquotesingle{} or \textquotesingle{}no\textquotesingle{}'', is replaced by \texttt{Reply with a JSON object only: \{"answer": "yes" or "no",
"confidence": an integer from 50 to 100 giving how sure you are\}.}, and a JSON schema constrains the output. We set
$p_{\text{yes}}$ to the stated confidence divided by 100 for a yes and to one minus it for a no, so the scene is
retrieved ($p_{\text{yes}} > 0.5$) exactly when the model answers yes, and scenes are ranked by $p_{\text{yes}}$ with
ties in scene order, as for the other methods. The stated confidences take 27 distinct values between 55 and 99, so
many scenes tie; breaking ties at random instead (mean of 300 random orders) changes the overall nDCG@10 from
$0.912$ to $0.900$. The API rejects a temperature setting for this model and does not allow reasoning to be switched
off, so we use adaptive thinking with effort set to low and a limit of 256 output tokens, and judge each pair once.
Two responses that reached the token limit before answering were rerun with the same settings. The instruction and
caption are sent as a cached prompt prefix reused across a scene's intents, which lowers cost without changing the
text the model reads. Appendix~\ref{app:runtime} reports cost and runtime.

\subsection{NL2LTL-Rule and RefAV}
\label{app:bl_prog}
\label{app:bl_nl2ltl}

Both baselines translate an intent once into an executable program, run it on every scene.

\paragraph{NL2LTL-Rule.}
A rule-based parser translates each intent using the first matching rule among regular expressions. Atomic propositions are evaluated using fixed thresholds over agents, without consistent variable binding across propositions. $\mathbf{F}$ and $\mathbf{G}$ evaluate scene-level truth, while $\mathbf{U}$ is approximated by conjunction. A scene is retrieved if the resulting Boolean formula is satisfied.

\paragraph{RefAV.}
RefAV~\citep{davidson2026refav} uses an LLM to generate Python programs composing atomic functions over (track, timestamp) pairs. We adapt its released pipeline (prompting, code extraction, and one error-repair round) using Qwen2.5-7B, with 8 in-context examples. Since our datasets lack certain Argoverse~2~\citep{wilson2023argoverse} attributes, we retain 15 of RefAV's 32 functions and add 4 for map zones and time-to-collision. One program is generated per intent and reused across datasets.

\section{Parsing}
\label{app:parsing}

\paragraph{What GCD does.} GCD uses its
own few-shot prompt and the model's JSON mode, checks the finished output against the DSL grammar character by
character, and on a violation re-prompts with the valid prefix appended, up to three times; the last output is then
used as is.

\paragraph{Prompts.} 
The LLM parsers send the system prompt with the intent
as the user message (Prompt~1). 
GCD sends its
own prompt through Ollama's generate endpoint in JSON mode with no system prompt, so the model's default system prompt
applies (Prompt~2).

\begin{llmprompt}[Prompt 1: LLM parser]
\begin{alltt}
\textbf{System:}
You are a compiler that translates natural-language traffic scenario queries into a formal JSON query
    using an STL-backbone DSL.

## Output schema

Return a single JSON object (no markdown, no explanation) with this structure:

\{
  "bindings": [
    \{"name": "<var>", "type": "<AgentType>"\}
  ],
  "constraints": [
    \{"kind": "distinct", "left": "<var>", "right": "<var>"\}
  ],
  "body": <Formula>
\}

### Agent types (use exactly these strings):
Vehicle, Pedestrian, Cyclist

### Formula nodes

NumericAtom (signal comparison):
  \{"kind": "NumericAtom", "signal": "<signal>", "args": ["<var>", ...], "op": "<comparator>", "value":
      <number>\}
  Comparators: >, >=, <, <=, ==, !=

RelationalAtom (geometric predicate):
  \{"kind": "RelationalAtom", "predicate": "<pred>", "args": ["<var>", ...], "params": \{\}\}

MapAtom (map-aware predicate):
  \{"kind": "MapAtom", "predicate": "<pred>", "args": ["<var>"], "params": \{\}\}

EventAtom (named event macro):
  \{"kind": "EventAtom", "name": "<macro>", "args": ["<var>", ...], "params": \{\}\}

Not:  \{"kind": "Not", "child": <Formula>\}
And:  \{"kind": "And", "items": [<Formula>, ...]\}
Or:   \{"kind": "Or", "items": [<Formula>, ...]\}

Eventually (bounded):
  \{"kind": "Eventually", "interval": [<a>, <b>], "child": <Formula>\}

Always (bounded):
  \{"kind": "Always", "interval": [<a>, <b>], "child": <Formula>\}

Until (bounded):
  \{"kind": "Until", "interval": [<a>, <b>], "left": <Formula>, "right": <Formula>\}

### Available signals

  accel(agent1) [m/s^2] {\fontfamily{ptm}\selectfont\textemdash} Longitudinal acceleration d|v|/dt
  closing_speed(agent1, agent2) [m/s] {\fontfamily{ptm}\selectfont\textemdash} Rate of distance decrease (positive = approaching)
  distance(agent1, agent2) [m] {\fontfamily{ptm}\selectfont\textemdash} Centroid-to-centroid distance
  heading(agent1) [deg] {\fontfamily{ptm}\selectfont\textemdash} Heading clockwise from north
  speed(agent1) [m/s] {\fontfamily{ptm}\selectfont\textemdash} Scalar speed |v|
  ttc(agent1, agent2) [s] {\fontfamily{ptm}\selectfont\textemdash} Time-to-collision: distance / closing_speed; +inf when not approaching
  yaw_rate(agent1) [deg/s] {\fontfamily{ptm}\selectfont\textemdash} Heading rate of change

### Available relational predicates

  ahead_of(agent1, agent2) {\fontfamily{ptm}\selectfont\textemdash} B in A\textquotesingle{}s forward half-plane for >= min_fraction of overlap
  approaching(agent1, agent2) {\fontfamily{ptm}\selectfont\textemdash} closing_speed(x,y,t) >= threshold_mps
  behind(agent1, agent2) {\fontfamily{ptm}\selectfont\textemdash} B in A\textquotesingle{}s rear half-plane for >= min_fraction of overlap
  conflict_proximity(agent1, agent2) {\fontfamily{ptm}\selectfont\textemdash} distance <= d AND ttc <= tau (same timestep)
  follow(agent1, agent2) {\fontfamily{ptm}\selectfont\textemdash} A behind B, similar heading/speed, within distance threshold
  near(agent1, agent2) {\fontfamily{ptm}\selectfont\textemdash} distance(x,y,t) <= threshold_m

### Available map predicates

  in_crosswalk(agent) {\fontfamily{ptm}\selectfont\textemdash} Agent centroid inside crosswalk polygon
  in_pedwait(agent) {\fontfamily{ptm}\selectfont\textemdash} Agent centroid inside pedestrian waiting zone
  in_sidewalk(agent) {\fontfamily{ptm}\selectfont\textemdash} Agent centroid inside sidewalk polygon
  inside(agent) {\fontfamily{ptm}\selectfont\textemdash} Agent centroid inside specified zone polygon
  on_stopbar(agent) {\fontfamily{ptm}\selectfont\textemdash} Agent centroid inside stop bar polygon

### Available event macros

  accelerating(agent1) {\fontfamily{ptm}\selectfont\textemdash} Agent accelerates
    expands to: accel(x) >= accel_thresh
  params: accel_thresh=1.0
  approach_stopbar(agent1) {\fontfamily{ptm}\selectfont\textemdash} Vehicle approaches the stop bar
    expands to: Eventually[0,T](near_stopbar(v) AND moving(v))
  cross_from_sidewalk(agent1) {\fontfamily{ptm}\selectfont\textemdash} Pedestrian crosses from sidewalk into crosswalk
    expands to: in_sidewalk(p) Until[0,T] in_crosswalk(p)
  decelerating(agent1) {\fontfamily{ptm}\selectfont\textemdash} Agent is decelerating
    expands to: accel(x) < accel_thresh
  params: accel_thresh=-1.0
  enter_crosswalk(agent1) {\fontfamily{ptm}\selectfont\textemdash} Agent transitions from outside to inside crosswalk
    expands to: Not(in_crosswalk(x)) Until[0,T] in_crosswalk(x)
  exit_crosswalk(agent1) {\fontfamily{ptm}\selectfont\textemdash} Agent transitions from inside to outside crosswalk
    expands to: in_crosswalk(x) Until[0,T] Not(in_crosswalk(x))
  follow_geom(agent1, agent2) {\fontfamily{ptm}\selectfont\textemdash} Agent A geometrically follows agent B
    expands to: Always[0,T](distance(x,y) <= d AND approaching(x,y))
  params: max_distance_m=25.0, closing_thresh=0.5
  hard_brake(agent1) {\fontfamily{ptm}\selectfont\textemdash} Agent brakes hard
    expands to: accel(x) <= accel_thresh
  params: accel_thresh=-2.5
  leave_pedwait(agent1) {\fontfamily{ptm}\selectfont\textemdash} Pedestrian leaves the waiting zone
    expands to: in_pedwait(p) Until[0,T] Not(in_pedwait(p))
  moving(agent1) {\fontfamily{ptm}\selectfont\textemdash} Agent is in motion
    expands to: speed(x) > speed_thresh
  params: speed_thresh=0.5
  near_miss(agent1, agent2) {\fontfamily{ptm}\selectfont\textemdash} Two agents have a near-miss conflict
    expands to: Eventually[0,T](distance(x,y) <= d AND ttc(x,y) <= tau)
  params: distance_m=3.0, ttc_s=1.5
  stop(agent1) {\fontfamily{ptm}\selectfont\textemdash} Agent is stationary
    expands to: speed(x) <= speed_thresh
  params: speed_thresh=0.5
  stop_at_stopbar(agent1) {\fontfamily{ptm}\selectfont\textemdash} Vehicle stops at the stop bar
    expands to: Eventually[0,T](on_stopbar(v) AND stop(v))
  turn_left(agent1) {\fontfamily{ptm}\selectfont\textemdash} Agent turns left (positive yaw rate)
    expands to: Eventually[0,T](yaw_rate(x) >= yaw_thresh)
  params: yaw_thresh=25.0
  turn_right(agent1) {\fontfamily{ptm}\selectfont\textemdash} Agent turns right (negative yaw rate)
    expands to: Eventually[0,T](yaw_rate(x) <= yaw_thresh)
  params: yaw_thresh=-25.0
  yield_to(agent1, agent2) {\fontfamily{ptm}\selectfont\textemdash} Vehicle yields to pedestrian at intersection
    expands to: Eventually[0,T](approach_stopbar(v) AND (in_pedwait(p) Until[0,T] in_crosswalk(p)) AND
        Eventually[0,T](hard_brake(v)) AND Always[0,T](NOT collision(v,p)))

## Rules

1. Each distinct entity in the query gets its own binding with a unique name.
2. For temporal ordering ("before", "then", "after"), use Until or nested Eventually.
3. For "while" or "and" (simultaneous), use And.
4. Use EventAtom for high-level behaviors (moving, stop, hard_brake, near_miss, etc.).
5. Use NumericAtom for explicit threshold comparisons (speed > X, distance < Y).
6. Use MapAtom for zone-based predicates (in_crosswalk, on_stopbar, etc.).
7. Temporal intervals [a, b] are in seconds. Use [0, 30] as default scene horizon.
8. Add distinct constraints between all binding pairs.
9. Only use signals, predicates, and macros from the lists above.
10. Do not include explanation text {\fontfamily{ptm}\selectfont\textemdash} output only the JSON object.

\textbf{User:} \placeholder{intent}
\end{alltt}
\end{llmprompt}

\begin{llmprompt}[Prompt 2: Grammar-constrained decoding (GCD)]
\begin{alltt}
\textbf{System:} \promptnote{(Ollama's default for Qwen2.5; GCD sets no system prompt)}

\textbf{User:}
You translate traffic queries to JSON. Use EventAtom macros when available.

Macros:
  accelerating(arity=1): Agent accelerates
  approach_stopbar(arity=1): Vehicle approaches the stop bar
  cross_from_sidewalk(arity=1): Pedestrian crosses from sidewalk into crosswalk
  decelerating(arity=1): Agent is decelerating
  enter_crosswalk(arity=1): Agent transitions from outside to inside crosswalk
  exit_crosswalk(arity=1): Agent transitions from inside to outside crosswalk
  follow_geom(arity=2): Agent A geometrically follows agent B
  hard_brake(arity=1): Agent brakes hard
  leave_pedwait(arity=1): Pedestrian leaves the waiting zone
  moving(arity=1): Agent is in motion
  near_miss(arity=2): Two agents have a near-miss conflict
  stop(arity=1): Agent is stationary
  stop_at_stopbar(arity=1): Vehicle stops at the stop bar
  turn_left(arity=1): Agent turns left (positive yaw rate)
  turn_right(arity=1): Agent turns right (negative yaw rate)
  yield_to(arity=2): Vehicle yields to pedestrian at intersection

Relations:
  ahead_of(arity=2): B in A\textquotesingle{}s forward half-plane for >= min_fraction of overlap
  approaching(arity=2): closing_speed(x,y,t) >= threshold_mps
  behind(arity=2): B in A\textquotesingle{}s rear half-plane for >= min_fraction of overlap
  conflict_proximity(arity=2): distance <= d AND ttc <= tau (same timestep)
  follow(arity=2): A behind B, similar heading/speed, within distance threshold
  near(arity=2): distance(x,y,t) <= threshold_m

Variables: V1,V2 for vehicles, P1,P2 for pedestrians, C1,C2 for cyclists.
Types: Vehicle, Pedestrian, Cyclist.
Temporal: "before"/"until" -> Until, "while" -> And.

Q: a vehicle brakes hard
A: \{"bindings":[\{"name":"V1","type":"Vehicle"\}],"body":\{"kind":"EventAtom","name":"hard_brake",
   "args":["V1"]\}\}
...   \promptnote{(5 more Q/A pairs)}

Q: \placeholder{intent}
A:
\end{alltt}
\end{llmprompt}

\section{Limitations}
\label{app:limitations}

\paragraph{Query cost.}
For every scene, the executor enumerates all type-consistent assignments of the query's agent variables and
evaluates the formula over the whole time grid for each one (Section~\ref{sec:retrieval_execution}). A query with
$n$ agent variables over a scene with $M$ agents of compatible types has up to $M^n$ assignments. The cost of a
query is therefore linear in the number of scenes, polynomial in scene density, and exponential in the number of
agent variables. Table~\ref{tab:runtime} shows the effect already at $n \le 2$: on the 940-scene LADDMS corpus,
two-agent intents take 15.3\,s per query on average, against 2.2\,s for single-agent intents, and the
95th-percentile query takes 37.9\,s. Of the 300 benchmark intents, 126 bind one agent and 164 bind two, so our
measurements do not characterize intents with three or more agent variables, where enumeration cost grows
fastest. All runtimes were measured on the 940-scene corpus; the large-corpus figures in
Appendix~\ref{app:runtime} are linear extrapolations, not measurements. Before \inq{} can serve interactive
search over large corpora, this cost must come down, for example by pruning scenes and bindings with cheap
necessary conditions (required agent types, zone occupancy, a distance bound) before full robustness evaluation,
and by indexing scenes on such conditions. In its current form, \inq{} is suited to batch scenario mining.

\paragraph{Scope of supported intents.}
\inq{} retrieves only what its DSL can express (Appendix~\ref{app:signals_predicates}).
(i)~\emph{Vocabulary.} Agent types are limited to vehicles, pedestrians and cyclists, and every signal is derived
from trajectories and map zones. Intents about traffic-signal state, lane topology, vehicle attributes or
appearance, visibility, weather, or traffic rules such as right of way are outside the language. Causal readings,
such as a vehicle braking \emph{because of} a pedestrian, can only be approximated by temporal and spatial
co-occurrence.
(ii)~\emph{Quantification.} Queries are existential, $\exists \mathcal{X}.\,\phi$, and a scene's score is a
maximum over assignments. Intents that quantify over all agents (``no vehicle moves while a pedestrian crosses'')
or count them (``at least five vehicles queue at the stop line'') cannot be written directly. Counting can be
approximated with additional distinct variables, which in turn raises the binding cost discussed above.
(iii)~\emph{Fixed thresholds.} Relations and event macros use fixed thresholds (e.g., for $near$ or
$hard\_brake$), so a vague or context-dependent term such as ``close'' or ``aggressive'' is mapped to a single
calibration, which may not match a given user's meaning or another site's traffic. Relational and map
predicates contribute a constant robustness $\pm\kappa$, so the ranking is graded only along signal-based
conditions.
(iv)~\emph{Map dependence.} Map-aware predicates require zone annotations. NGSIM and INTERACTION lack these and
other semantic information the full benchmark needs, so their map-aware and interaction-event queries could not
be evaluated (Table~\ref{tab:dataset_stats}).
Finally, the 300 benchmark intents were enumerated from the DSL's grammar coverage
(Section~\ref{sec:exp_setup}). The benchmark therefore measures how accurately \inq{} answers intents that its
language can express. It does not measure what fraction of the intents real users pose falls inside that
language, and we have not measured that fraction.

\paragraph{Open-set intents.}
The parser is conditioned on the registered vocabulary, and only validated programs are executed
(Section~\ref{sec:gcsp}). An intent that needs a concept outside the language therefore either yields no valid
program or is mapped to the closest expressible program. In the second case, the retrieved scenes satisfy a
weaker or different query than the one asked, and the robustness score, which is computed with respect to the
program, does not reveal the gap. We leave open-set intents to future work and see four directions.
First, \emph{scope detection}: the parser could report alongside the program which parts of the intent it could
not express, and abstain when a core part is missing, so that users see what was actually searched.
Second, \emph{vocabulary extension}: the parser reads its vocabulary from a registry rather than learning it, so
new predicates and macros can be added without retraining. An LLM could propose definitions of new macros as
compositions of existing signals, to be admitted only after type checking and review on labeled examples.
Third, \emph{new signals}: attaching further sources to the scene model, such as signal phases, lane graphs, or
perception attributes, would bring intents beyond pure kinematics into scope while keeping formal semantics.
Fourth, \emph{hybrid retrieval}: the expressible part of an intent could be executed formally as a filter, and
the remainder scored by a learned model, such as an LLM judge or a text--scene embedding, on the filtered
candidates. Formal guarantees would then hold only for the executed part, and the output should state which part
each score rests on.

\paragraph{Scope of the comparison.}
The comparisons over the full benchmark use only open-weight models run locally: the Qwen2.5 parsers (0.5B to 7B),
the LLM-as-Judge baselines (Qwen2.5-7B and 14B), and the program generator in our RefAV adaptation (Qwen2.5-7B).
Our margin over the strongest baseline therefore holds for open-weight models of up to 14B parameters and a local
compute budget. We evaluated one proprietary frontier model, Claude Opus 5.5, in one role, as an LLM judge, and on
the 30 expert-written queries Q01--Q30 only (Tables~\ref{tab:retrieval_prf} and~\ref{tab:ranking_quality}). On
these queries its F1 is not significantly different from that of \inq{} ($0.706$ versus $0.753$; paired difference
$+0.047$, 95\% CI $[-0.082,0.163]$), and it ranks better (nDCG@10 $0.912$ versus $0.782$), at \$1.71 and about
270\,s per query against no API cost and 11.4\,s for \inq{} (Appendix~\ref{app:runtime}). On this subset, a
frontier judge thus closes the accuracy gap but not the cost gap; it also sends every scene description to an
external service and returns no executable program or robustness witness. Thirty queries give wide confidence
intervals, and we did not evaluate other frontier models, frontier models as parsers or program generators, or
other prompts and reasoning budgets.

\end{document}